\documentclass[11pt]{article}
\usepackage[margin=1in]{geometry}
\usepackage[T1]{fontenc}
\usepackage{lmodern}
\usepackage{microtype}
\usepackage{amsmath,amssymb}
\usepackage{booktabs}
\usepackage{graphicx}
\usepackage{xcolor}
\usepackage{rotating}
\usepackage{placeins}
\usepackage{tikz}
\usetikzlibrary{arrows.meta,fit,positioning}
\usepackage[hidelinks]{hyperref}
\usepackage[numbers,sort&compress]{natbib}

\newcommand{\BaseMap}{61.5}

\newcommand{\BaseMacs}{3.68}
\newcommand{\BaseCpu}{18.7}
\newcommand{\BaseGpu}{6.52}
\newcommand{\DynMap}{50.8}
\newcommand{\DynMacs}{13.23}
\newcommand{\DynGpu}{11.42}
\newcommand{\GaterMacs}{9.54}
\newcommand{\GaterRatio}{2.6}
\newcommand{\BestTau}{0.5}
\newcommand{\BestMap}{53.3}

\newcommand{\BestMacsRed}{14\%}

\newcommand{\BestCpu}{20.4}
\newcommand{\BestGpu}{5.96}
\newcommand{\BestClosed}{18\%}

\newcommand{\GatesTotal}{5{,}689}
\newcommand{\Sections}{72}
\newcommand{\CalibN}{1{,}000}
\newcommand{\EpochsPOne}{10}
\newcommand{\EpochsPTwo}{12}
\newcommand{\EpochsTotal}{22}
\newcommand{\SevenMap}{66.3}
\newcommand{\SevenMacs}{12.1}
\newcommand{\SevenDrop}{3.8}
\newcommand{\SevenRed}{17\%}
\newcommand{\SevenLine}{68.6}
\newcommand{\SevenGap}{2.3}
\newcommand{\TwoBase}{1.95}
\newcommand{\TwoNine}{1.92}
\newcommand{\TwoEight}{1.91}
\newcommand{\TwoSeven}{1.74}

\newcommand{\TwoSevenFull}{4.39 ms}

\newcommand{\idleRam}{1826}
\newcommand{\idlePower}{3.6}
\newcommand{\TxGater}{15.3}
\newcommand{\TxDyn}{23.5}
\newcommand{\TxGaterRatio}{1.9}
\newcommand{\TxIntN}{8.22}
\newcommand{\TxFpN}{8.23}

\newcommand{\OrinIdle}{6.8}
\newcommand{\OrinGater}{2.45}
\newcommand{\OrinGaterRatio}{1.1}

\newcommand{\OrinN}{2.14}

\title{From Dynamic Gating to Static Masks: Learned Channel Pruning\\for YOLO, Measured from Consumer GPUs to the Edge}
\author{Hector Andres Acosta Pozo\thanks{Corresponding author. Work done at Kyungpook National University; the author is now an independent researcher.}
\qquad Soon Ki Jung\\[4pt]
School of Computer Science and Engineering\\
Kyungpook National University, Daegu, Republic of Korea\\
\texttt{hectorandac@knu.ac.kr}}
\date{}

\begin{document}
\maketitle

\begin{abstract}
Detectors on fixed cameras run every channel of a network trained for all scenes. We learn which channels a
deployment can drop and measure what removing them buys, from consumer GPUs to embedded Jetson Orin Nano and TX2
devices. We evaluate YOLOv6-N, YOLOv6-S, and YOLOv6-M. One
learned logit per channel, initialized from Taylor importance and trained under a gradual budget on the network
that is deployed, gives a static mask that we fold into the re-parameterized weights and remove exactly with
dependency-graph pruning. On VOC the pruned YOLOv6-N keeps 62.1 mAP@0.5:0.95 at 12\% fewer MACs against 63.5
unpruned, where magnitude pruning to the same MACs reaches 42 and masks from a per-image gating network 57. The
recipe carries over to YOLOv6-S and M. With silenced alignment and percentile calibration, their
quantization-aware INT8 engines lose 0.8 and 0.9 points against floating point; the aligned YOLOv6-N loses 1.4
(62.0 in FP16, 60.6 in INT8). What the removed
channels buy depends on the device. On consumer GPUs a nano detector is launch-bound at batch 1 and pruning buys no
latency. On a Jetson Orin Nano, whose tensor cores process channels in tiles, the pruned models are only 1.5--7\%
faster in FP16, and in INT8 the nano model aligned to 8 is 7\% slower than unpruned while aligned to 32 it ties it;
INT8 and batching give 1.3--2.5$\times$ the throughput there. On the older, compute-bound Jetson TX2 the pruned models are up to
13\% faster in FP16, use up to 15\% less energy per image, and remove another 6--8\% of YOLOv6-N's latency at every
input size from 352 to 512 pixels for 1.1--1.4 mAP. YOLOv6 is released only at a few fixed widths;
pruning gives operating points between them without new pretraining, though below the interpolated line; a pruned M is dominated by plain S. Dynamic gating, where the work started, is a
negative result: the gating network costs \GaterRatio{} times YOLOv6-N and its masks lose 7--14 points.
On the fixed-camera dataset ROAD-SEC one static mask removes 24\% of the MACs for 1.2 mAP, 7.6 above the
gater's masks at that cost; per-camera masks remove no more, and per-camera training gains 2--5 points with or without
pruning. Code, logs and scripts are released.
\end{abstract}

\section{Introduction}

Traffic, retail and security cameras are mounted once and then look at one scene. A detector
trained on a broad dataset carries capacity for objects, scales and contexts that a given camera
never sees, and on edge hardware that capacity is paid for in every frame. Two families of methods
remove it. Static pruning removes channels or filters once, using weight magnitude or a learned
importance score~\citep{li2017pruning,liu2017slimming,molchanov2016pruning,fang2023depgraph}.
Dynamic networks skip computation per input~\citep{han2021dynamic,lin2017runtime,wang2018skipnet,gao2019fbs,hua2019channel,chen2019you}.
Video-analytics systems take a third route and specialize a small model per stream~\citep{kang2017noscope,jiang2018chameleon}.

We prune YOLOv6~\citep{li2023yolov6} with one learned gate per channel. Each gate is a single logit,
initialized from a Taylor estimate of the channel's importance and trained with the detection loss and a
gradually tightened budget on the network that will be deployed. The resulting mask is folded into the
re-parameterized weights and the closed channels are removed with dependency-graph pruning, so the
deployed model is a smaller dense network that computes exactly what the masked one does. On Pascal VOC
the pruned YOLOv6-N keeps 62.1 mAP@0.5:0.95 at 12\% fewer MACs and 26\% fewer parameters, against 63.5
for the unpruned detector given the same epochs; weight-magnitude pruning to the same MACs recovers only
to 42, and masks derived from an input-dependent gating network to 57. The recipe carries over unchanged
to YOLOv6-S and YOLOv6-M, and with two fixes (channels reopened for tensor-core alignment start silent,
and activation ranges are calibrated by percentile) the quantization-aware INT8 engines of S and M lose 0.8 and
0.9 points against their floating-point accuracy; the aligned YOLOv6-N, without those fixes, loses 1.4.

We then measure what the removed channels buy on two consumer GPUs and on two embedded NVIDIA Jetson
devices. On the consumer GPUs a nano detector is launch-bound at batch 1 and pruning buys no latency. On a
Jetson Orin Nano, the current edge module with INT8 tensor cores, the pruned models gain 1.5--7\% in FP16:
the GPU processes channels in tiles, so removing a few channels per layer saves little, and a nano detector at
batch 1 does not fill it. In INT8 the nano and S models aligned to 8 are even 5--7\% slower than unpruned, because TensorRT's
INT8 kernels take 32-channel vectors; widths aligned to 32 remove the penalty, and the pruned model then ties the
unpruned one. INT8 and batching are worth far more on this device. On the older Jetson TX2 every engine is
compute-bound, and the pruned models are faster and use less energy per image, by roughly half to 0.7 of their
MAC reduction once channel counts are aligned. There the gain composes with input resolution: at every input size from $352$ to $512$ pixels, pruning YOLOv6-N removes another 6--8\% of the TX2 latency and 7--9\% of the energy per image for 1.1--1.4 mAP, and pruned N at $384$ and $352$ pixels are on the accuracy--latency front where no unpruned input size is. It complements a smaller input rather than replacing it: at $416$ an unpruned N at $384$ is both faster and more accurate than the pruned N. We also place the pruned
models honestly. YOLOv6 is released only at a few fixed widths (N, S, M and L), so pruning is a way to get operating
points between the official sizes without pretraining a new width; those points sit below the line
interpolated between the sizes, a pruned M is dominated by a plain S, and at a matched TX2 latency a
smaller input alone costs less accuracy than pruning alone.

The title records where the work started. A GaterNet~\citep{chen2019you} that reads each image and
closes the channels the scene does not need costs \GaterRatio{} times YOLOv6-N, so per-image gating is
slower than the network it gates, and the static masks derived from its gate statistics lose 7--14 mAP
points. Section~\ref{sec:dynamic} reports that path as a negative result; what survived from it is the
budget loss and the idea of reading a deployment's mask off learned gates.

Our contributions are:
\begin{itemize}
\item Static per-channel gates with Taylor initialization and a gradual budget, trained on the network that
is deployed, which prune YOLOv6-N to 12\% fewer MACs for 1.4 mAP, where magnitude pruning and masks from a
dynamic gater trained under the same budget lose 22 and 6--7 points.
\item An exact deployment path from learned gates to a dense pruned network: a static mask, folding the mask
into re-parameterized weights, and dependency-graph channel removal, verified numerically against the masked
model; and channel alignment (to multiples of eight for FP16, of 32 for INT8 tensor cores) that is free in accuracy once the reopened channels start
at zero output, which is also what lets the pruned YOLOv6-S and M quantize to INT8 within a point.
\item Measurements with one shared protocol on an RTX 5090, a laptop RTX 2080, a Jetson Orin Nano and a Jetson
TX2, including batch size, input size, FP16 and INT8, power and energy per frame on the edge devices, on-device
accuracy checks, the combination of pruning with input resolution, and the finding that INT8 tensor-core kernels
need widths aligned to 32 channels, not 8, for a pruned model to reliably keep its speed.
\item An honest placement of the pruned models against the YOLOv6 width ladder and against input-size reduction,
and a measurement of dynamic channel gating that includes the gating network, which shows that its cost exceeds
the savings for a nano-scale detector on every device we tried.
\item A test of the scene-specific premise on the fixed cameras of ROAD-SEC with static gates: one mask shared by
all cameras removes a quarter of the MACs for 1.2 mAP, and per-camera masks remove no more.
\end{itemize}
We report negative results as such: where pruning does not help, we say so and give the measurement.

\section{Related work}

\paragraph{Pruning.} Filter pruning removes whole output channels ranked by norm, learned
scaling factors or a Taylor estimate of the loss change~\citep{li2017pruning,liu2017slimming,molchanov2016pruning,molchanov2019importance};
SlimYOLOv3~\citep{zhang2019slimyolov3} applies network slimming to a YOLO detector. Modern detectors couple
channels through concatenation and re-parameterized branches, which DepGraph~\citep{fang2023depgraph}
handles by grouping dependent layers, and isomorphic pruning~\citep{fang2024isomorphic} ranks within
structurally comparable groups. We use the same dependency analysis, but the channels to remove
come from learned gates rather than from an importance heuristic. Two studies frame how pruning results
should be read: \citet{liu2019rethinking} show that a pruned architecture trained from scratch often
matches the pruned-and-fine-tuned one, and \citet{blalock2020state} that pruning papers rarely compare
against simply using a smaller architecture. Our comparison against the next narrower member of the
YOLOv6 family follows that advice, and the width ladder of compound scaling~\citep{tan2019efficientnet}
is the baseline the pruned models are measured against.

\paragraph{Learned gates and masks for pruning.} Learning a gate per channel and closing it under a
sparsity or budget term is an established way to prune: Gate Decorator~\citep{you2019gate} multiplies
each channel by a scaling gate and ranks by a Taylor estimate, $L_0$ regularization~\citep{louizos2018learning}
learns stochastic hard-concrete gates, and DMCP~\citep{guo2020dmcp} learns channel counts under a FLOPs
constraint. The same idea scales to language models: Sheared LLaMA~\citep{xia2024sheared} learns
structured masks with a target architecture as a constraint. HALP~\citep{shen2022halp} prunes against
measured latency rather than FLOPs, which addresses the gap between MACs and speed that we measure.
Our static gates are closest to Gate Decorator and to hard-concrete masks; what we add is the comparison
with an input-dependent gater trained under the same budget, an exact path to a deployable network,
and measurements on deployed engines.

\paragraph{Dynamic networks.} Runtime neural pruning~\citep{lin2017runtime}, SkipNet~\citep{wang2018skipnet},
feature boosting and suppression~\citep{gao2019fbs}, channel gating~\citep{hua2019channel} and
GaterNet~\citep{chen2019you} adapt computation per input; see~\citep{han2021dynamic} for a survey.
Their savings are usually reported in FLOPs of the gated network. We count the gating network too,
which reverses the conclusion for small detectors.

\paragraph{Quantization.} Quantization-aware training~\citep{jacob2018quantization} and calibrated
post-training INT8~\citep{wu2020integer} are the standard route to integer inference on GPUs.
\citet{kuzmin2023pruning} compare pruning and quantization at equal compression and find quantization
usually better; our deployed-latency measurements point the same way for small detectors.

\paragraph{Scene specialization.} NoScope~\citep{kang2017noscope} and Chameleon~\citep{jiang2018chameleon}
exploit the stationarity of video streams with specialized models and configurations. Closest to
this work, \citet{lee2023scene} build a scene-specific detector for fixed cameras on embedded
hardware. GDIP~\citep{kalwar2023gdip} uses gating for image processing in adverse weather rather
than for computation. Here specialization is expressed as a channel mask on a shared detector.

\section{Method}
\label{sec:method}

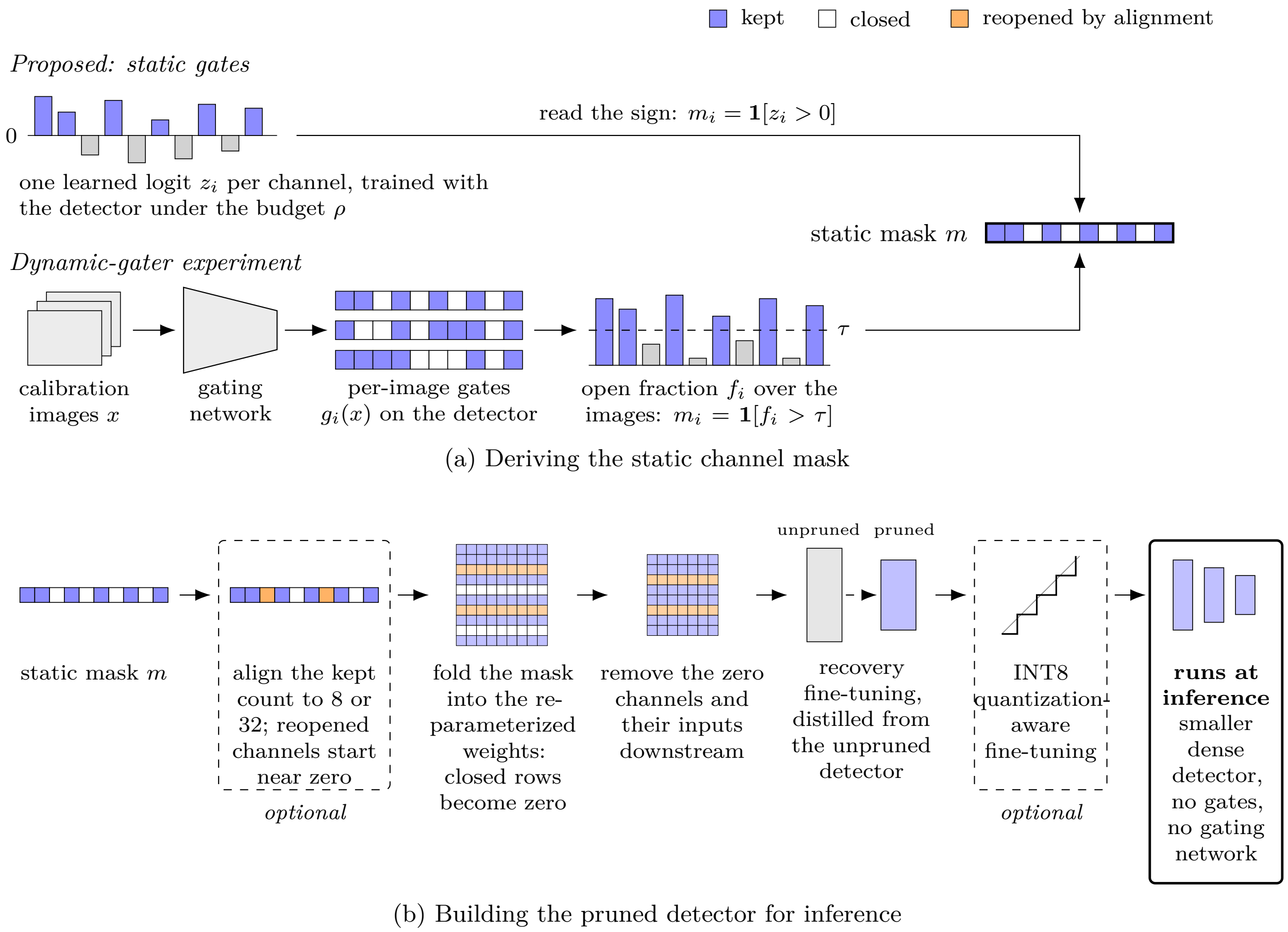
\begin{figure}[!htb]
\centering
\colorlet{gkept}{blue!45}\colorlet{greop}{orange!60}\colorlet{gzero}{white}
\newcommand{\gstrip}[4]{\foreach \v [count=\i from 0] in {#4} {
  \ifnum\v=1 \def\gc{gkept}\else\ifnum\v=2 \def\gc{greop}\else\def\gc{gzero}\fi\fi
  \draw[fill=\gc, line width=0.3pt] ({#1+\i*#3},{#2-#3/2}) rectangle ++(#3,#3);}}
\newcommand{\ggrid}[5]{\foreach \v [count=\i from 0] in {#5} {
  \ifnum\v=1 \def\gc{gkept!55}\else\ifnum\v=2 \def\gc{greop!60}\else\def\gc{gzero}\fi\fi
  \foreach \j in {1,...,#4} {\draw[fill=\gc, line width=0.2pt] ({#1+(\j-1)*#3},{#2-\i*#3}) rectangle ++(#3,-#3);}}}
\begin{tikzpicture}[font=\footnotesize, >={Latex[length=2mm]},
  pan/.style={anchor=north, font=\footnotesize, inner sep=0pt},
  sub/.style={anchor=west, font=\footnotesize\itshape, inner sep=0pt},
  lab/.style={font=\scriptsize, align=center, anchor=north, inner sep=1pt}]
\gstrip{9.0}{0}{0.22}{1}\node[anchor=west, font=\scriptsize] at (9.27,0) {kept};
\gstrip{10.4}{0}{0.22}{0}\node[anchor=west, font=\scriptsize] at (10.67,0) {closed};
\gstrip{12.1}{0}{0.22}{2}\node[anchor=west, font=\scriptsize] at (12.37,0) {reopened by alignment};
\node[sub] at (0,-0.6) {Proposed: static gates};
\draw[line width=0.3pt] (0.25,-1.5) -- (3.45,-1.5);
\foreach \h [count=\i from 0] in {.5,.3,-.25,.45,-.35,.2,-.3,.4,-.2,.35} {
  \pgfmathparse{\h>0?1:0}
  \ifnum\pgfmathresult=1 \def\gc{gkept}\else\def\gc{gray!35}\fi
  \draw[fill=\gc, line width=0.3pt] ({0.34+\i*0.3},-1.5) rectangle ++(0.22,\h);}
\node[font=\scriptsize, anchor=east] at (0.25,-1.5) {0};
\node[lab, text width=62mm, anchor=north west, align=left] at (0.1,-1.95) {one learned logit $z_i$ per channel, trained with the detector under the budget $\rho$};
\draw[->] (3.7,-1.5) -- node[above, font=\scriptsize] {read the sign: $m_i = \mathbf{1}[z_i > 0]$} (13.75,-1.5) -- (13.75,-2.5);
\node[sub] at (0,-3.15) {Dynamic-gater experiment};
\foreach \d in {0.24,0.12,0} {\draw[fill=gray!15, line width=0.3pt] ({0.25+\d},{-4.45+\d}) rectangle ++(0.95,0.7);}
\node[lab, text width=20mm] at (0.85,-4.6) {calibration images $x$};
\draw[->] (1.6,-4.0) -- (2.15,-4.0);
\draw[fill=gray!15, line width=0.4pt] (2.25,-3.45) -- (3.45,-3.75) -- (3.45,-4.25) -- (2.25,-4.55) -- cycle;
\node[lab, text width=18mm] at (2.85,-4.6) {gating network};
\draw[->] (3.55,-4.0) -- (4.1,-4.0);
\gstrip{4.2}{-3.62}{0.24}{1,1,0,1,0,1,0,1,0,1}
\gstrip{4.2}{-4.0}{0.24}{1,0,0,1,0,1,1,1,0,1}
\gstrip{4.2}{-4.38}{0.24}{1,1,1,1,0,0,0,1,0,1}
\node[lab, text width=28mm] at (5.4,-4.6) {per-image gates $g_i(x)$ on the detector};
\draw[->] (6.75,-4.0) -- (7.3,-4.0);
\draw[line width=0.3pt] (7.45,-4.45) -- (10.55,-4.45);
\foreach \h [count=\i from 0] in {.95,.8,.3,1,.1,.7,.35,.95,.1,.85} {
  \pgfmathparse{\h>0.5?1:0}
  \ifnum\pgfmathresult=1 \def\gc{gkept}\else\def\gc{gray!35}\fi
  \draw[fill=\gc, line width=0.3pt] ({7.54+\i*0.3},-4.45) rectangle ++(0.22,{\h*0.9});}
\draw[dashed, line width=0.4pt] (7.45,-4.0) -- (10.6,-4.0) node[right, font=\scriptsize, inner sep=1pt] {$\tau$};
\node[lab, text width=36mm] at (9.0,-4.6) {open fraction $f_i$ over the images: $m_i = \mathbf{1}[f_i > \tau]$};
\draw[->] (11.0,-4.0) -- (13.75,-4.0) -- (13.75,-3.0);
\gstrip{12.55}{-2.75}{0.24}{1,1,0,1,0,1,0,1,0,1}
\draw[line width=0.9pt] (12.55,-2.87) rectangle (14.95,-2.63);
\node[anchor=east, font=\footnotesize] at (12.45,-2.75) {static mask $m$};
\node[pan] at (8.2,-5.5) {(a) Deriving the static channel mask};
\begin{scope}[yshift=-4mm]
\gstrip{0.15}{-7.0}{0.19}{1,1,0,1,0,1,0,1,0,1}
\node[lab, text width=20mm] at (1.1,-7.85) {static mask $m$};
\draw[->] (2.2,-7.0) -- (2.6,-7.0);
\gstrip{2.85}{-7.0}{0.19}{1,1,2,1,0,1,2,1,0,1}
\node[lab, text width=21mm] (l1) at (3.8,-7.85) {align the kept count to 8 or 32; reopened channels start near zero};
\draw[dashed, rounded corners=2pt, line width=0.4pt] (2.7,-6.3) rectangle (4.9,-9.5);
\node[font=\scriptsize\itshape, anchor=north] at (3.8,-9.55) {optional};
\draw[->] (5.0,-7.0) -- (5.4,-7.0);
\ggrid{5.75}{-6.35}{0.13}{9}{1,1,2,1,0,1,2,1,0,1}
\node[lab, text width=21mm] at (6.35,-7.85) {fold the mask into the re-parameterized weights: closed rows become zero};
\draw[->] (7.3,-7.0) -- (7.7,-7.0);
\ggrid{8.2}{-6.48}{0.13}{7}{1,1,2,1,1,2,1,1}
\node[lab, text width=21mm] at (8.65,-7.85) {remove the zero channels and their inputs downstream};
\draw[->] (9.6,-7.0) -- (10.0,-7.0);
\draw[fill=gray!20, line width=0.3pt] (10.25,-7.6) rectangle ++(0.45,1.2);
\draw[fill=gkept!55, line width=0.3pt] (11.2,-7.45) rectangle ++(0.45,0.9);
\draw[->, dashed] (10.75,-7.0) -- (11.15,-7.0);
\node[font=\tiny, anchor=south] at (10.4,-6.4) {unpruned};
\node[font=\tiny, anchor=south] at (11.5,-6.4) {pruned};
\node[lab, text width=20mm] at (10.95,-7.85) {recovery fine-tuning, distilled from the unpruned detector};
\draw[->] (11.9,-7.0) -- (12.3,-7.0);
\draw[gray, line width=0.3pt] (12.75,-7.5) -- (13.75,-6.5);
\draw[line width=0.6pt] (12.75,-7.5) -- (12.95,-7.5) -- (12.95,-7.25) -- (13.2,-7.25) -- (13.2,-7.0) -- (13.45,-7.0) -- (13.45,-6.75) -- (13.7,-6.75) -- (13.7,-6.5);
\node[lab, text width=18mm] at (13.25,-7.85) {INT8 quantization-aware fine-tuning};
\draw[dashed, rounded corners=2pt, line width=0.4pt] (12.4,-6.3) rectangle (14.1,-9.5);
\node[font=\scriptsize\itshape, anchor=north] at (13.25,-9.55) {optional};
\draw[->] (14.2,-7.0) -- (14.6,-7.0);
\foreach \x/\h in {14.95/0.9,15.35/0.7,15.75/0.5} {\draw[fill=gkept!55, line width=0.3pt] (\x,{-7.0-\h/2}) rectangle ++(0.25,\h);}
\draw[rounded corners=2pt, line width=0.9pt] (14.65,-6.3) rectangle (16.35,-10.7);
\node[lab, text width=15mm, font=\scriptsize\bfseries] at (15.5,-7.85) {runs at inference};
\node[lab, text width=15mm] at (15.5,-8.5) {smaller dense detector, no gates, no gating network};
\node[pan] at (8.2,-10.95) {(b) Building the pruned detector for inference};
\end{scope}
\end{tikzpicture}
\caption{Method overview. Each cell is one channel. (a) Two ways to obtain a static channel mask. The proposed
static gates read it directly from the signs of the learned per-channel logits. The dynamic-gater experiment
(Section~\ref{sec:dynamic}) derives it by aggregating the gating network's per-image decisions over calibration
images. (b) Either mask becomes a deployable detector by the same steps; dashed frames are optional. Only the last
step runs at inference: the gates and the gating network exist during training only.}
\label{fig:overview}
\end{figure}

Figure~\ref{fig:overview} gives the whole path: how a static mask is learned, by the proposed static gates or, in
the experiment of Section~\ref{sec:dynamic}, from a gating network, and how that mask becomes the detector that
runs at inference.

\subsection{Channel gates and the budget loss}

Every convolutional block of the YOLOv6 backbone, neck and head stems is gated: the block output after its
activation is multiplied channel-wise by a gate, $y = \phi(\mathrm{conv}(x)) \odot g$. On YOLOv6-N this gives
\GatesTotal{} gates over \Sections{} blocks; the detection-head prediction layers are never gated. Gates are
binary, $g = \mathbf{1}[z > 0]$ for a logit $z$. During training, improved semantic
hashing~\citep{kaiser2018discrete,chen2019you} adds Gaussian noise to the logits, $\tilde z = z + \epsilon$
with $\epsilon \sim \mathcal{N}(0, 1)$, and the forward pass uses the hard gate $\mathbf{1}[\tilde z > 0]$ with
the gradient of the soft gate $g_\alpha = \mathrm{clamp}(1.2\,\sigma(\tilde z) - 0.1, 0, 1)$
(straight-through~\citep{bengio2013estimating}). The noise is annealed linearly to zero at 75\% of training,
so the last epochs see exactly the gates used at inference. The objective is the YOLOv6 detection loss plus a
budget on the mean gate value, which penalizes only the open fraction above a target $\rho$:
\begin{equation}
\mathcal{L}_{\text{gate}} = \lambda \cdot \max\Big(0,\; \tfrac{1}{C}\textstyle\sum_i g_i - \rho\Big),
\end{equation}
with $\lambda = 40$. Because the penalty is a mean over all $C$ gates, each gate receives only $\lambda / C$ of
it, so a large $\lambda$ is needed, and an unconstrained sparsity penalty at that scale closes nearly every
channel (Section~\ref{sec:dyntrain}). The budget is lowered gradually, $\rho = 0.95, 0.9, 0.85$ and then the
target (0.8 unless stated), each step held for three epochs, so that the detector recovers between closures.
Training starts from a checkpoint in which the COCO-pretrained detector has been fine-tuned on the target data
with every gate open.

\subsection{Static gates}

Each gate has its own learned logit, $z_i = s\,w_i$ with $s = 10$, and does not depend on the input. The scale
matters: a single logit receives only $\lambda / C$ of the budget gradient, and with $s = 1$ no gate closed in
fifteen epochs; the reparameterization multiplies the effective learning rate of the logits by $s^2$. The
logits are initialized by rank from a first-order Taylor estimate of each channel's importance (the absolute
loss gradient with respect to its gate, summed over 100 batches of the open-gate model), from $+0.5$ for the
least important to $+3.5$ for the most, so every gate starts open and the budget decides which close. Because
the gates do not depend on the input, the mask is read directly off the signs of the logits after training,
and the second phase trains exactly the network that is deployed: every step sees the kept channels at the
current budget, with no gating network and no gap between the masks seen in training and the one deployed.

\subsection{Physical removal}

A masked channel still costs a dense convolution, so the mask has to become a smaller network.
We first fold batch normalization into the preceding convolutions and re-parameterize the RepVGG
blocks~\citep{ding2021repvgg} into single $3{\times}3$ convolutions. For a closed channel $i$ we
then zero row $i$ of the producing convolution's weight and its bias. Because every activation in
the network satisfies $\phi(0) = 0$ (ReLU and SiLU), the block output is exactly $\phi(\mathrm{conv}(x)) \odot g$,
and the gates can be dropped. The all-zero output channels, and the matching input channels of every
consumer, are then removed with dependency-graph pruning~\citep{fang2023depgraph}. Where a channel is
coupled to other layers through concatenation, we remove it only if it is zero in all of them. We
check each step numerically: the baked model
matches the masked gated model exactly (the maximum absolute output difference is zero), and the pruned model
matches the baked one within $8.1 \times 10^{-4}$
(box coordinates are in pixels at $512{\times}512$).

\subsection{Hardware-aligned masks}

Tensor-core kernels pad channel counts to multiples of eight, so a pruned layer with an odd channel count can
be slower than the unpruned one (Section~\ref{sec:dynquant}). We optionally round each layer's kept count up to
a multiple of eight, reopening closed channels, the most frequently open over the calibration images first. The reopened
channels must start at zero output rather than with the weights they had when their gates closed, which the
second phase no longer trained: we zero their bias and their weights except one entry of $10^{-8}$, so that
dependency-graph pruning keeps them. The aligned network then computes exactly what the unaligned one does,
and recovery decides what the reopened channels learn (Section~\ref{sec:s}).

\subsection{Recovery and quantization-aware fine-tuning}

After removal the pruned network is fine-tuned for 20 epochs, with a soft-target binary cross-entropy on the
class logits and a relative mean-squared error on the neck feature maps (dropped for levels whose channel count
differs after removal) distilling from the unpruned fine-tuned detector. For INT8 we add three epochs of
quantization-aware fine-tuning (fake-quantized per-channel INT8 weights and per-tensor INT8 activations at
every convolution input, straight-through gradients, distilled from the unpruned detector), exported as a QDQ
graph to TensorRT, with activation ranges calibrated from the maximum or from the mean per-batch 99.99th
percentile of $|x|$.

\section{Experiments}

\subsection{Setup}

\paragraph{Data.} Pascal VOC~\citep{everingham2010pascal} in the standard 07+12 protocol: training on
VOC2007 and VOC2012 trainval (16{,}551 images) and testing on VOC2007 test (4{,}952 images),
excluding objects marked difficult. For the scene-specific study we use ROAD-SEC, a dataset of
$600{\times}600$ frames from fixed security cameras over roads (9{,}265 training, 2{,}926 validation and
1{,}030 test frames, one class), in which seven cameras and their rain, dawn and snow subsets can be
identified from the frame names. We report COCO-style mAP@0.5:0.95 and mAP@0.5.

\paragraph{Models and training.} We use the official YOLOv6 v0.4.0 implementation of the N, S and M models,
fine-tuned from their COCO-pretrained weights~\citep{lin2014coco} with the upstream hyperparameters and data
augmentation, at $512{\times}512$. For YOLOv6-N the open-gate checkpoint is the first phase of the gated model of
Section~\ref{sec:dynamic} (10 epochs with every gate open), and the unpruned reference is the first-round baseline
given 10 more epochs (63.5 mAP, Table~\ref{tab:ft}); for S and M the COCO-pretrained detector is trained for 10
epochs on VOC with every static gate open, and the reference is that model given 10 more epochs (70.1 and 72.9),
so each reference has seen as many VOC epochs as the pruned models. The references also serve as distillation
teachers. The second phase runs 15 epochs at batch 32, followed by removal and recovery. The first-round models
were trained on one RTX 2080 Super Max-Q (8 GB); the second phase, recovery and every later run on RTX 5090 GPUs,
some of them shared with other jobs, which does not affect the reported latencies (measured afterwards on idle
devices unless stated). Static masks are read off the gates; masks from the gater use $N = \CalibN{}$ training
images (Section~\ref{sec:dynamic}).

\paragraph{Measurement.} All models are evaluated by the same script, with identical letterbox
preprocessing, confidence threshold 0.001, NMS IoU 0.65 and at most 300 detections. MACs and
parameters are counted on the deployed networks (batch normalization folded, RepVGG re-parameterized).
Latencies are TensorRT engines built from the same ONNX export (median of 300 timed runs after 50 warm-up
runs on the consumer GPUs, 200 after 30 for the batched measurements; the Jetson protocol is given in
Section~\ref{sec:orin}). Every latency includes box decoding and excludes NMS.

\subsection{Static gates on YOLOv6-N}
\label{sec:v2}

\begin{table}[t]
\centering
\small
\caption{Second-phase variants on VOC2007 test, all at the same budget ($\rho = 0.8$ unless stated), 15 second-phase epochs at batch 32 from the same open-gate checkpoint, static masks from 1{,}000 training images, and 10 epochs of fine-tuning after removal (with distillation from the unpruned detector where marked). Closed: fraction of gates closed by the mask. Top: static per-channel gates (Section~\ref{sec:method}) and magnitude pruning; bottom: masks from the dynamic gater of Section~\ref{sec:dynamic}, whose reference rows reproduce the recipe of Table~\ref{tab:ft} under this schedule. The unpruned detector given the same epochs scores 63.5.}
\label{tab:v2}
\resizebox{\linewidth}{!}{%
\begin{tabular}{lrrrrr}
\toprule
Second phase & Closed (\%) & GMACs & Params (M) & mAP & mAP after FT \\
\midrule
Static gates $\rho=0.8$, plain FT & 20.8 & 3.18 & 3.30 & 61.1 & 61.2 \\
Static gates $\rho=0.8$, distilled FT & 20.8 & 3.18 & 3.30 & 61.1 & 61.2 \\
Static gates $\rho=0.8$, second seed & 20.0 & 3.20 & 3.37 & 60.9 & 61.4 \\
Static gates $\rho=0.9$ & 10.6 & 3.44 & 4.05 & 62.7 & 63.3 \\
Static gates $\rho=0.7$ & 30.7 & 2.93 & 2.59 & 58.2 & 58.4 \\
Static gates $\rho=0.6$ & 40.7 & 2.65 & 1.96 & 52.6 & 53.3 \\
\midrule
Static $\rho=0.8$, channels aligned to 8 & 17.6 & 3.24 & 3.41 & 52.2 & 61.1 \\
\quad same, 20 epochs of recovery & 17.6 & 3.24 & 3.41 & -- & 62.1 \\
Magnitude (DepGraph), 4 rounds to the same MACs & -- & 3.19 & 4.19 & 0.1 & 41.7 \\
\midrule
Gater, reference recipe (hard gates, annealed noise) $\tau=0.5$ & 19.5 & 3.02 & 3.15 & 54.1 & 55.4 \\
Gater, reference recipe (hard gates, annealed noise) $\tau=0.7$ & 21.6 & 2.94 & 2.99 & 53.2 & 54.6 \\
+ gradual budget $\rho: 0.95 \to 0.8$ $\tau=0.5$ & 19.3 & 2.99 & 3.13 & 54.7 & 56.0 \\
+ gradual budget $\rho: 0.95 \to 0.8$ $\tau=0.7$ & 22.1 & 2.87 & 2.91 & 53.1 & 55.0 \\
+ gradual budget, distillation in FT $\tau=0.5$ & 21.4 & 2.95 & 2.99 & 55.1 & 56.7 \\
+ gradual budget, distillation in FT $\tau=0.7$ & 23.4 & 2.86 & 2.83 & 53.7 & 55.8 \\
+ gradual budget, distillation in phase 2 and FT $\tau=0.5$ & 19.7 & 3.00 & 3.10 & 55.8 & 57.2 \\
+ gradual budget, distillation in phase 2 and FT $\tau=0.7$ & 22.2 & 2.90 & 2.90 & 54.4 & 56.2 \\
Table~\ref{tab:ft} gater, $\tau=0.5$ aligned to 8 & 13.9 & 3.32 & 3.42 & 51.8 & 56.1 \\
Table~\ref{tab:ft} gater, $\tau=0.7$ aligned to 8 & 18.0 & 3.20 & 3.11 & 50.8 & 55.0 \\
\bottomrule
\end{tabular}}
\end{table}

Table~\ref{tab:v2} gives the static recipe on YOLOv6-N at four budgets, against magnitude pruning and
against masks from the dynamic gater of Section~\ref{sec:dynamic} trained under the same schedule. At
$\rho = 0.8$ the per-channel logits close 21\% of the gates and the pruned network scores 61.1
mAP@0.5:0.95 at 3.18 GMACs \emph{before} any fine-tuning, 2.4 below the unpruned detector given the same
epochs; a second seed gives 60.9/61.4. Fine-tuning adds almost nothing (61.2), with or without the teacher,
because the second phase already trains the kept weights at the final budget. At a looser budget the loss
vanishes: $\rho = 0.9$ closes 11\% of the gates (3.44 GMACs) at 62.7 before and 63.3 after fine-tuning, 0.2
below the unpruned detector. At tighter budgets the recipe keeps 58.4 at 2.93 GMACs ($\rho = 0.7$, 31\%
closed) and 53.3 at 2.65 GMACs ($\rho = 0.6$, 41\% closed). Aligning the $\rho = 0.8$ mask's channel counts to
multiples of eight reopens 3\% of the gates (3.24 GMACs) at no cost in accuracy after recovery (61.1), and
twenty epochs of recovery instead of ten raise it to 62.1, 1.4 points below the unpruned detector at 12\% fewer
MACs and 26\% fewer parameters. This is the nano model we deploy in the rest of the paper.

The alternatives do much worse at the same cost. Global $L_2$-magnitude pruning with DepGraph to the same
MACs, iterated over four rounds with five recovery epochs each and ten at the end, distilled, collapses the
detector to near zero in every round and recovers to 41.7, where the single-shot version of
Table~\ref{tab:ft} reached 41.9. The best mask from the dynamic gater, with the gradual budget and
distillation in both phases, reaches 55.8 at 3.00 GMACs before and 57.2 after fine-tuning, 5.3 points below
the static gates before fine-tuning and 4.0 after. Section~\ref{sec:whystatic} discusses why.

\subsection{Latency and quantization on consumer GPUs}

\begin{table}[t]
\centering
\small
\caption{TensorRT engines of the second-phase models, batch 1, median latency in ms (mAP@0.5:0.95 / ms). INT8 is quantization-aware: three epochs with fake-quantized per-channel weights and per-tensor activations, distilled from the unpruned detector, exported as a QDQ graph. The RTX 2080 rows were measured in one session on an idle GPU; the 5090 rows likewise.}
\label{tab:v2trt}
\resizebox{\linewidth}{!}{%
\begin{tabular}{lrrr}
\toprule
Model (GMACs) & 5090 FP16 & 5090 INT8 (QAT) & 2080 FP16 \\
\midrule
YOLOv6-N +10 ep (3.68 GMACs) & 63.4 / 0.25 & 62.4 / 0.25 & 63.5 / 1.00 \\
Table~\ref{tab:ft} gater $\tau=0.5$ +FT (3.15) & 55.4 / 0.28 & -- & 55.4 / 1.02 \\
\quad aligned to 8 (3.32) & 56.1 / 0.26 & -- & 56.1 / 0.98 \\
\quad $\tau=0.7$ aligned to 8 (3.20) & 55.0 / 0.25 & -- & 55.0 / 1.00 \\
Static $\rho=0.8$ +FT (3.18) & 61.1 / 0.27 & 60.3 / 0.28 & 61.2 / 1.32 \\
\quad aligned to 8 (3.24) & 61.1 / 0.26 & -- & 61.1 / 1.10 \\
\quad aligned, 20 ep recovery (3.24) & 62.0 / 0.26 & 60.6 / 0.26 & 62.0 / 0.96 \\
Magnitude, 4 rounds (3.19) & 41.7 / 0.26 & 40.0 / 0.28 & -- \\
\bottomrule
\end{tabular}}
\end{table}

Table~\ref{tab:v2trt} measures the pruned models as TensorRT engines on an RTX 5090 and a laptop RTX 2080
Super Max-Q, with the reference rows re-measured in the same session. On the 5090 every engine of this size
runs in 0.25--0.28 ms at batch 1 regardless of its MACs or precision: the device is launch-bound, FP16 and
INT8 cost the same, and pruning changes nothing but memory. On the 2080 the FP32 engines track MACs
(1.83--1.86 ms against 2.03 for the baseline, 9\% faster at 12\% fewer MACs), and alignment is what makes FP16
compose with pruning: the unaligned static engine takes 1.32 ms in FP16, 32\% slower than the unpruned 1.00 ms,
while the aligned engines take 0.96--1.10 ms, within the run-to-run spread of this laptop GPU (the same aligned
network measured twice gives 0.98 and 1.10) and not reliably faster than the baseline. Quantization-aware
fine-tuning recovers most of what post-training INT8 lost (Table~\ref{tab:quant}): the unpruned INT8 engine goes
from 59.6 to 62.4, 1.0 below FP16, and the aligned static model's INT8 engine scores 60.6. At this scale the
saving on a consumer GPU is in MACs, parameters and engine size, not in batch-1 latency.

\paragraph{Batched inference.} Table~\ref{tab:batch} repeats the FP16 measurement at larger batch sizes,
since a launch-bound device hides MACs at batch 1. On the 5090 the aligned static engines pull ahead as
the batch grows: 3--4\% faster than the unpruned engine at batch 16 and 9--10\% at batch 64, where the
12\% cut in MACs finally shows, while the unaligned engines stay 4--5\% slower at batch 16. On the 2080
the picture does not change with batch size: aligned engines tie the baseline at batches 8 and 16 (the 1.23 ms
baseline at batch 1 in Table~\ref{tab:batch} is an outlier of this laptop GPU's spread; Table~\ref{tab:v2trt} measures 1.00 ms) and
unaligned ones are 2--3\% slower, so on Turing this network is bound by something other than
arithmetic at every batch size we tried.

\begin{table}[t]
\centering
\small
\caption{Batched FP16 TensorRT latency of the nano engines, median ms per batch, one engine built per batch size. The 5090 shared its memory with another resident process; the 2080 was idle.}
\label{tab:batch}
\resizebox{\linewidth}{!}{%
\begin{tabular}{lrrrrrrrr}
\toprule
 & \multicolumn{5}{c}{RTX 5090, batch} & \multicolumn{3}{c}{RTX 2080, batch} \\
\cmidrule(lr){2-6} \cmidrule(lr){7-9}
Model (GMACs) & 1 & 8 & 16 & 32 & 64 & 1 & 8 & 16 \\
\midrule
YOLOv6-N +10 ep (3.68 GMACs) & 0.26 & 0.46 & 0.76 & 1.32 & 3.02 & 1.23 & 3.54 & 6.49 \\
Table~\ref{tab:ft} gater $\tau=0.5$ (3.15, unaligned) & 0.31 & 0.49 & 0.80 & -- & -- & 1.00 & 3.63 & 6.60 \\
\quad aligned to 8 (3.32) & 0.28 & 0.46 & 0.74 & -- & -- & 0.98 & 3.57 & 6.56 \\
Static $\rho=0.8$ (3.18, unaligned) & 0.30 & 0.49 & 0.79 & 1.31 & 2.81 & 1.00 & 3.63 & 6.66 \\
\quad aligned to 8 (3.24) & 0.27 & 0.45 & 0.73 & 1.28 & 2.71 & 0.97 & 3.54 & 6.50 \\
\quad aligned, 20 ep recovery (3.24) & 0.30 & 0.46 & 0.73 & 1.26 & 2.76 & 0.97 & 3.59 & 6.57 \\
\bottomrule
\end{tabular}}
\end{table}

\subsection{Larger detectors: YOLOv6-S and YOLOv6-M}
\label{sec:s}

\begin{table*}[t]
\centering
\small
\caption{YOLOv6-S and YOLOv6-M on VOC2007 test with the static recipe: Taylor-initialized static gates, 15 second-phase epochs with the gradual budget, mask aligned to multiples of eight, 20 epochs of distilled recovery. mAP is mAP@0.5:0.95 of the aligned model before and after recovery. Line: the accuracy that linear interpolation between the next-smaller and this family member (N and S for S, S and M for M, each given the same epochs) predicts at the same MACs. INT8 is the quantization-aware TensorRT engine with activation ranges calibrated from the maximum and from the 99.99th percentile. Silenced alignment starts the channels reopened by alignment at zero output instead of their stale weights. Latency is the batch-1 median in ms; the 5090 rows of the $\rho=0.9$, $0.7$ and M models were measured on a second 5090 shared with another process.}
\label{tab:s}
\resizebox{\linewidth}{!}{%
\begin{tabular}{lrrrrrrrrrrr}
\toprule
 & & & & \multicolumn{3}{c}{mAP} & \multicolumn{2}{c}{INT8 calibration} & \multicolumn{3}{c}{Latency (ms)} \\
\cmidrule(lr){5-7} \cmidrule(lr){8-9} \cmidrule(lr){10-12}
Model & Closed (\%) & GMACs & Params (M) & before FT & after FT & line & max & p99.99 & 5090 FP32 & 5090 FP16 & 2080 FP16 \\
\midrule
YOLOv6-S, +10 epochs & 0.0 & 14.56 & 18.51 & -- & 70.1 & -- & 69.0 & 69.4 & 1.30 & 0.37 & 1.95 \\
\quad static $\rho=0.9$ & 7.8 & 13.89 & 16.35 & 55.1 & 68.9 & 69.7 & 67.1 & 68.4 & 1.40 & 0.40 & 1.92 \\
\quad static $\rho=0.8$ & 17.3 & 13.07 & 13.79 & 54.6 & 67.8 & 69.2 & 62.5 & 66.6 & 0.97 & 0.37 & 1.91 \\
\quad static $\rho=0.7$ & 27.2 & 12.09 & 11.10 & 39.5 & 66.3 & 68.6 & 64.1 & 65.8 & 1.02 & 0.38 & 1.74 \\
\quad $\rho=0.8$, silenced alignment & 17.3 & 13.07 & 13.78 & 66.9 & 67.9 & 69.2 & -- & 67.1 & 0.97 & 0.37 & -- \\
\midrule
YOLOv6-M, +10 epochs & 0.0 & 27.99 & 34.82 & -- & 72.9 & -- & 72.0 & 71.8 & 3.20 & 0.76 & 3.58 \\
\quad static $\rho=0.8$ & 17.5 & 25.45 & 26.55 & 0.1 & 70.2 & 72.4 & 55.5 & 59.5 & 2.78 & 0.69 & 3.44 \\
\quad $\rho=0.8$, silenced alignment & 17.5 & 25.45 & 26.54 & 69.3 & 70.4 & 72.4 & -- & 69.5 & 2.68 & 0.70 & -- \\
\bottomrule
\end{tabular}}
\end{table*}

Table~\ref{tab:s} applies the recipe unchanged to YOLOv6-S (width multiplier 0.5, 14.56 GMACs and 18.5 M
parameters at $512{\times}512$ in deploy form, four times the nano) at $\rho = 0.9$, $0.8$ and $0.7$, and to
YOLOv6-M (CSP backbone and neck, width 0.75, 27.99 GMACs and 34.8 M parameters) at $\rho = 0.8$, with the
mask aligned to eight and 20 epochs of distilled recovery, as for the nano. The gates behave as they did there:
the S masks close 10\%, 20\% and 30\% of the gates at the three budgets, alignment reopens 2--3 points of that,
and the recovered models score 68.9 at 13.9 GMACs ($\rho = 0.9$, 1.2 below the 70.1 reference), 67.8 at 13.1
GMACs ($\rho = 0.8$, 2.3 below at 10\% fewer MACs and 26\% fewer parameters) and \SevenMap{} at \SevenMacs{}
GMACs ($\rho = 0.7$, \SevenDrop{} below at \SevenRed{} fewer MACs). Forty recovery epochs instead of twenty on
the $\rho = 0.8$ model reach 68.1, 0.3 more, with the curve flat from epoch 22. The pruned M closes 20\% of the
gates and recovers to 70.2 at 25.45 GMACs, 2.7 below its 72.9 reference at 9\% fewer MACs and 24\% fewer
parameters (70.4 with the silenced alignment described below).

On the consumer GPUs the larger models do convert some MACs into time. On the 5090 the FP32 engine of the
$\rho = 0.8$ S model runs in 0.97 ms against 1.30 for the reference, 25\% faster at 10\% fewer MACs, but in FP16
both take 0.37 ms, so even a 13 GMAC network is launch-bound at batch 1 on that device (the $\rho = 0.7$ engine
also loses 0.7 points in FP16 on the 5090, the one S engine that does). On the 2080 the S engines scale with MACs,
a little: FP32 goes from 5.06 ms for the reference to 4.90 and 4.74 for $\rho = 0.9$ and $0.8$ (6\% faster at
10\% fewer MACs) and \TwoSevenFull{} for $\rho = 0.7$ (13\% faster at 17\% fewer); FP16 from \TwoBase{} to
\TwoNine{}, \TwoEight{} and \TwoSeven{} ms (11\% at $\rho = 0.7$), and at batch 16 the $\rho = 0.8$ and $0.7$
engines are 3\% and 10\% faster per batch (17.3 and 16.0 against 17.8 ms). The pruned M engines are 13\% faster
in FP32 and 10\% in FP16 on the 5090 and 6\% and 4\% on the 2080, at the same accuracy except in FP16 on the
5090, which loses 4--6 points on both pruned M engines while the same graphs lose nothing on the 2080, a
kernel-selection effect on that GPU like the one Table~\ref{tab:quant} showed for a nano model.

\paragraph{Quantization and the cost of alignment.} Quantization-aware INT8 with activation ranges
calibrated from the maximum costs the unpruned S 1.1 points but the aligned $\rho = 0.8$ S 5.3 and the
aligned M 14.7, and alignment itself costs far more before recovery than on the nano (68.1 to 55.1 at
$\rho = 0.9$, 66.9 to 54.6 at $\rho = 0.8$ and 65.2 to 39.5 at $\rho = 0.7$ for S, against 61.1 to 52.2 for the
nano). A per-layer sensitivity analysis (each convolution quantized alone, and all but the worst
few) traces the INT8 loss to a handful of convolutions in the stride-32 neck block and head branch whose input
activations peak at 990 in the pruned S and 35{,}000 in the pruned M, against at most 95 and 252 in
the unpruned models; a per-tensor INT8 scale set by such a peak leaves the other activations of the layer
almost no levels. Calibrating from the 99.99th percentile instead of the maximum
recovers most of it for S ($\rho = 0.8$: 62.5 to 66.6; $\rho = 0.9$: 67.1 to 68.4; $\rho = 0.7$: 64.1 to
65.8; unpruned 69.0 to 69.4) but only part of it for M (55.5 to 59.5). The outliers come from alignment:
the channels that alignment reopens kept the weights they had when their gates closed, they are what
collapses the aligned models before recovery, and recovery compensates for them with large activations
downstream. Starting the reopened channels at zero output instead makes the aligned network compute
exactly what the unaligned one does: before recovery the aligned $\rho = 0.8$ models score 66.9 (S)
and 69.3 (M), identical to their unaligned masks, instead of 54.6 and 0.1. After the same recovery they
reach 67.9 and 70.4, and with percentile calibration their INT8 engines score 67.1 and 69.5, 0.8 and 0.9
below their float accuracy. Alignment, which buys the tensor-core speed, is therefore free in accuracy
once the reopened channels start silent, and with both fixes the static recipe composes with INT8 at under a
point for S and M; the aligned nano model of Table~\ref{tab:v2trt}, quantized without them, loses 1.4.

\subsection{Edge deployment on a Jetson Orin Nano}
\label{sec:orin}

On both consumer GPUs a nano detector is launch-bound at batch 1, so whether removing channels makes a
detector faster where compute is scarce needs an edge device. Our main edge device is an NVIDIA Jetson Orin Nano
Super developer kit (Ampere GPU with 1024 CUDA cores and 32 tensor cores, 8 GB of memory shared with the CPU,
L4T R36.5, CUDA 12.6, TensorRT 10.3) in its MAXN\_SUPER power mode with \texttt{jetson\_clocks}, so the GPU clock is
pinned at its 1.02 GHz maximum (tegrastats reports 991--999 MHz under load), the memory at 3.2 GHz and the fan at full speed. Unlike older Jetson modules it has INT8 tensor
cores, so INT8 is a real deployment option and pruning can be tested together with it. Section~\ref{sec:tx2}
repeats the deployment on a Jetson TX2, an older device without INT8 tensor cores that is fully compute-bound.

\paragraph{Protocol.} Each model is exported from the same deploy-form PyTorch module as before to an
opset-13 ONNX graph with box decoding at a fixed input shape, and \texttt{trtexec} builds one engine per
precision, input size and batch size on the device (FP32, FP16, post-training INT8 with entropy calibration on
the 512 calibration images of Table~\ref{tab:quant}, and the quantization-aware QDQ graphs of Section~\ref{sec:s};
1 GB workspace; one shared timing cache). Each engine is timed in three runs of 15 s after 3 s of warm-up, with a
spin-waiting host thread and per-iteration times exported, and we report the median, 90th and 99th percentile of
the host-to-host latency per batch (input copy, inference, output copy) and the median GPU compute time, averaged
over the three runs, with their standard deviation. While each run executes, \texttt{tegrastats} samples every
100 ms the board input power (VDD\_IN), the GPU and CPU rails, the GPU clock, temperatures and system memory;
energy per image is board input power divided by throughput. The idle board draws \OrinIdle{} W in this state.
For accuracy, every batch-1 engine runs on the device over the first 500 VOC2007 test images, letterboxed on the
host exactly as the evaluation script does at the engine's input size, and its outputs are scored on the host with
the same NMS and COCO evaluation; the reference is ONNX Runtime FP32 on the same graph and images. The full matrix
is in Appendix~\ref{app:orin}; scripts, raw logs and the aggregated JSON are included as ancillary files.

\begin{table*}[t]
\centering
\small
\caption{YOLOv6 on the Jetson Orin Nano Super (MAXN\_SUPER, clocks locked, TensorRT 10.3, batch 1, $512{\times}512$).
mAP: mAP@0.5:0.95 on the full VOC2007 test from the desktop evaluation; $\Delta$: on-device FP16 engine against ONNX Runtime
FP32 on the same 500 test images. Latency: host-to-host median over three runs of 15 s after 3 s of warm-up (ms), which
includes the input and output copies; GPU: median GPU compute time of the same runs (ms). Latency cut:
FP16 latency reduction against the unpruned model of the same width, $1 - t/t_{\mathrm{unpruned}}$ (\%). INT8: post-training, entropy
calibration on 512 training images; QAT: the quantization-aware QDQ graph; their mAP is on-device over the 500 test images.
Power: mean board input (VDD\_IN) in FP16; energy: board input per image in FP16.}
\label{tab:orin}
\resizebox{\linewidth}{!}{%
\begin{tabular}{lrrrrrrrrrrrrrr}
\toprule
 & & & & FP32 & \multicolumn{3}{c}{FP16} & \multicolumn{3}{c}{INT8 (PTQ)} & \multicolumn{2}{c}{INT8 (QAT)} & & \\
\cmidrule(lr){5-5} \cmidrule(lr){6-8} \cmidrule(lr){9-11} \cmidrule(lr){12-13}
Model & GMACs & mAP & $\Delta$ & ms & ms & GPU & Cut (\%) & ms & GPU & mAP$_{500}$ & ms & mAP$_{500}$ & W & mJ/image \\
\midrule
YOLOv6-N & 3.68 & 63.5 & -0.12 & 3.61 & 2.14 & 1.93 & -- & 1.60 & 1.41 & 62.7 & 1.65 & 64.6 & 16.0 & 31 \\
N static $\rho=0.8$, aligned to 8 & 3.24 & 62.1 & -0.07 & -- & 2.11 & 1.90 & 1.5 & 1.71 & 1.52 & 62.6 & 1.77 & 63.0 & 15.5 & 29 \\
N static $\rho=0.8$, aligned to 32 & 3.43 & 61.6 & 0.04 & -- & 2.11 & 1.90 & 1.5 & 1.59 & 1.40 & 61.5 & -- & -- & 15.8 & 30 \\
YOLOv6-S & 14.56 & 70.1 & -0.13 & 7.13 & 3.95 & 3.71 & -- & 2.40 & 2.21 & 68.0 & 3.26 & 70.5 & 19.2 & 71 \\
S static $\rho=0.8$, silenced & 13.07 & 67.9 & -0.08 & -- & 3.86 & 3.63 & 2.1 & 2.53 & 2.34 & 66.1 & 3.27 & 69.0 & 18.7 & 68 \\
S static $\rho=0.7$ & 12.09 & 66.3 & -0.06 & -- & 3.69 & 3.45 & 6.6 & 2.37 & 2.17 & 64.3 & -- & -- & 18.3 & 63 \\
YOLOv6-M & 27.99 & 72.9 & -0.01 & 14.49 & 7.55 & 7.31 & -- & 4.68 & 4.48 & 72.8 & -- & -- & 20.0 & 146 \\
M static $\rho=0.8$, silenced & 25.45 & 70.4 & -0.02 & -- & 7.26 & 7.02 & 3.9 & 4.57 & 4.36 & 71.1 & -- & -- & 19.6 & 138 \\
\midrule
GaterNet alone (ResNet-18) & 9.54 & -- & -- & -- & 2.45 & 2.27 & -- & 1.25 & 1.12 & -- & -- & -- & 22.2 & 50 \\
\bottomrule
\end{tabular}}
\end{table*}

\paragraph{Where the time goes.} The Orin is only partly compute-bound at batch 1. FP16 is 1.7$\times$ faster
than FP32 for YOLOv6-N (3.61 to 2.14 ms), 1.8$\times$ for S and 1.9$\times$ for M, with the on-device mAP within
0.2 points of ONNX Runtime FP32 for every model; GPU compute is 90\% of the host-to-host latency for N and 97\% for M,
the rest being the input and output copies (about 0.2 ms). But the GPU time of the nano engine does not follow its
work: shrinking the input from 512 to 384 pixels removes 44\% of the pixels and only 15\% of the GPU time (1.93 to
1.64 ms), and the board draws 16.0 W for N against 20.0 W for M at four times the MACs (\OrinIdle{} W idle). A nano
detector at batch 1 does not fill this GPU. Measurements are stable: across three runs the median latency varies
by less than 0.6\%, and the GPU clock stays at 991--999 MHz in every run.

\paragraph{Pruning buys little latency in FP16.} At batch 1 the aligned nano model (12\% fewer MACs) is 1.5\% faster
than the unpruned one (2.11 against 2.14 ms), the S models at 10\% and 17\% fewer MACs 2\% and 7\% faster, and the
pruned M at 9\% fewer MACs 4\% faster (Table~\ref{tab:orin}). Energy per image falls a little more than latency,
because the pruned engines also draw slightly less power: 5\% for the nano model, 5\% and 11\% for S, 6\% for M.
That the latency does not follow the MACs is clearest from a second nano model with the same mask but every width
rounded up to a multiple of 32 instead of 8 (3.43 instead of 3.24 GMACs, 61.6 mAP after the same 20 epochs of
recovery): its FP16 engine runs in exactly the time of the aligned-to-8 one (1.90 ms GPU compute for both), so
on this GPU the cost of a layer is set by the tensor-core tiles its channel count fills, not by its MACs, and
removing a few channels per layer saves little.

\paragraph{INT8 needs wider alignment.} Post-training INT8 makes every engine faster than FP16, by 1.3$\times$ for N
(2.14 to 1.60 ms) and 1.6$\times$ for S and M, for 1.2 to 3.6 points on the device (N 65.5 to 62.7 on the 500 images).
Here the aligned pruned models are a problem: the nano model aligned to 8 is 7\% \emph{slower} than the unpruned
one in INT8 (1.71 against 1.60 ms), and the aligned S at $\rho = 0.8$ 5\% slower. The engine's layer report shows
why: TensorRT's INT8 convolutions take 32-channel vectors, and eight convolutions of the pruned nano model, in
the SPPF block and the first neck layers, whose widths (24, 48, 56, 72, 112, 152) are multiples of 8 but not of 32
or which read such tensors, leave INT8 for FP16 or FP32, with seven extra format conversions around them. With the widths aligned to 32 every convolution of the pruned model runs in INT8, as in the
unpruned engine, and the slowdown disappears (1.59 ms, 1\% faster than unpruned), but so does most of the gain.
The quantization-aware QDQ graphs score 0.4--1.9 points above post-training INT8 for N and 2.5--2.9 for S, but run
slower than it on this TensorRT version (1.65 against 1.60 ms for N, 3.26 against 2.40 ms for S), between INT8 and
FP16; on the Orin, post-training INT8 is the faster and quantization-aware INT8 the more accurate option.

\begin{table*}[t]
\centering
\small
\caption{Batching on the Orin Nano Super ($512{\times}512$). Per-image GPU compute time (median batch compute time divided by
the batch size, ms) at batch 1, 4 and 8; throughput (images/s, from \texttt{trtexec}'s queries per second, which overlap consecutive inferences) and board-input energy per image (mJ) at batch 8.
The aligned-to-32 model is the same mask as the aligned-to-8 one with widths rounded up to multiples of 32 and 20 epochs of
recovery (Section~\ref{sec:orin}).}
\label{tab:orinbatch}
\resizebox{\linewidth}{!}{%
\begin{tabular}{lrrrrrrrrrr}
\toprule
 & \multicolumn{5}{c}{FP16} & \multicolumn{5}{c}{INT8 (PTQ)} \\
\cmidrule(lr){2-6} \cmidrule(lr){7-11}
Model & b1 & b4 & b8 & img/s & mJ & b1 & b4 & b8 & img/s & mJ \\
\midrule
YOLOv6-N & 1.93 & 1.34 & 1.24 & 799 & 26.4 & 1.41 & 0.86 & 0.77 & 1295 & 14.5 \\
N static $\rho=0.8$, aligned to 8 & 1.90 & 1.31 & 1.21 & 823 & 25.3 & 1.52 & 0.90 & 0.89 & 1103 & 16.4 \\
N static $\rho=0.8$, aligned to 32 & 1.90 & 1.31 & 1.21 & 817 & 25.8 & 1.40 & 0.84 & 0.76 & 1322 & 14.2 \\
\midrule
YOLOv6-S & 3.71 & 3.00 & 2.96 & 336 & 66.8 & 2.21 & 1.58 & 1.71 & 574 & 32.1 \\
S static $\rho=0.8$, silenced & 3.63 & 2.92 & 2.88 & 346 & 64.2 & 2.34 & 1.63 & 1.86 & 538 & 32.9 \\
S static $\rho=0.7$ & 3.45 & 2.76 & 2.72 & 366 & 60.3 & 2.17 & 1.52 & 1.46 & 687 & 27.6 \\
\bottomrule
\end{tabular}}
\end{table*}

\paragraph{Batching fills the GPU, pruning still adds little.} Table~\ref{tab:orinbatch} repeats the measurement at
batch 4 and 8, the case of several cameras sharing one device. Batching is the largest gain we measured on the Orin:
at batch 8 the unpruned nano engine processes 799 images per second in FP16 and 1{,}295 in INT8, against 518 and
709 at batch 1, and energy per image falls from 30.9 to 26.4 mJ in FP16 and from 19.2 to 14.5 mJ in INT8. Pruning
gains no more at larger batches for the nano model (2--3\% per image at batch 8 in FP16, with either alignment); for
S at $\rho = 0.7$ it grows to 8\% in FP16 and 15\% in INT8 at batch 8. The INT8 penalty of alignment to 8 also grows
with the batch: 16\% slower per image than unpruned for the nano model at batch 8, against 2\% faster when aligned
to 32.

\subsection{A compute-bound edge GPU: Jetson TX2}
\label{sec:tx2}

The same engines on an NVIDIA Jetson TX2 (Pascal GPU with 256 CUDA cores, no INT8 tensor cores, 8 GB of shared
memory, JetPack 4.6.6, TensorRT 8.2.1, MAXN with \texttt{jetson\_clocks} at a fixed 1.3 GHz GPU clock) show the
other end of the range, with the same protocol and accuracy checks; the graphs at other input sizes are scored
there with ONNX Runtime FP32 on the host over the full VOC2007 test. The full TX2 tables are in
Appendix~\ref{app:tx2}.

\begin{figure}[t]
\centering
\includegraphics[width=\linewidth]{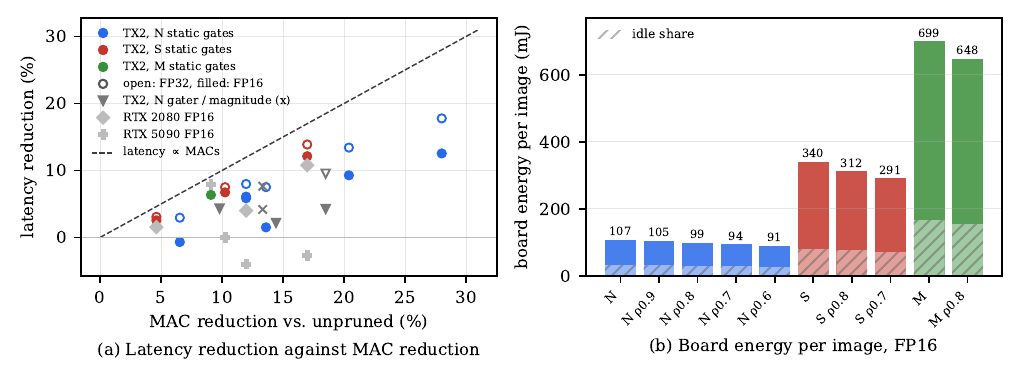}
\caption{On the TX2 pruning converts about half to 0.7 of the MAC reduction into latency, more than on either
consumer GPU, and energy per image follows latency. (a) Latency reduction against MAC reduction relative to the
unpruned model of the same width, batch 1; colours give the width, filled markers FP16 and open markers FP32 on the TX2,
grey the dynamic-gater and magnitude masks and the consumer GPUs; points on the dashed line convert MACs into time one
for one. (b) Board energy per image in FP16 at batch 1; the hatched part is what the idle board alone draws over the
same time.}
\label{fig:tx2speed}
\end{figure}

\paragraph{Compute-bound, and pruning pays more.} The TX2 spends its batch-1 time on arithmetic: tegrastats reports
the GPU 99\% busy in every run and GPU compute is 97--99.8\% of the host-to-host latency of every engine. FP16 is the
first and largest gain (1.5$\times$ for YOLOv6-N, 12.51 to 8.23 ms; 1.7$\times$ for S, 1.8$\times$ for M), and INT8 is
not an option: TensorRT 8.2 refuses the QDQ graphs on this GPU, and the calibrated implicit-INT8 engines fall back to
FP16 kernels (\TxIntN{} against \TxFpN{} ms for N). On this device the pruned models convert more of their MACs into
time than on the Orin (Table~\ref{tab:tx2}, Figure~\ref{fig:tx2speed}): in FP16 at batch 1 the nano models at 12\%,
20\% and 28\% fewer MACs ($\rho = 0.8$ aligned, $0.7$, $0.6$) take 6\%, 9\% and 13\% less time, the S models at 5\%,
10\% and 17\% fewer MACs 3\%, 7\% and 12\% less, and the pruned M 6\% less, between 0.45 and 0.71 of the relative MAC
reduction; at the smallest reduction (nano at $\rho = 0.9$, 7\%) nothing. Alignment matters as on the 2080: the
unaligned $\rho = 0.8$ nano engine (14\% fewer MACs) is only 2\% faster than the baseline. Power stays nearly constant
because the GPU is saturated either way (12.6--13.0 W for the nano models against \idlePower{} W idle), so energy per
image follows latency: 107 to 99 mJ for the aligned nano model, 340 to 291 mJ for S at $\rho = 0.7$. The masks from the
dynamic gater and from magnitude pruning, at 10--18\% fewer MACs, run as fast as the static masks of similar cost but
5--20 points less accurate.

The two devices bracket the range of edge GPUs. The older TX2 has few cores and no tensor cores, so every channel
removed is arithmetic saved; the Orin's tensor cores process channels in tiles, a nano detector at batch 1 does not
fill them, and the same masks save a quarter of the TX2's relative gain for the nano model, a third for S at $\rho = 0.8$
and 55--60\% for S at $\rho = 0.7$ and M. On a modern edge GPU the deployment knobs that matter
first are precision and batch size; channel pruning at this scale is worth a few percent and needs channel counts
aligned to the INT8 kernels' 32-channel vectors.

\subsection{Operating points between the official sizes}
\label{sec:family}

YOLOv6 is released with COCO-pretrained weights only at a few fixed widths (N at 0.25, S at 0.5, M at 0.75, and L).
A user who needs a detector between two of them has two options that need no new pretraining: take the smaller
official size, or prune the larger one. The comparison that is often drawn, against the line between consecutive
sizes~\citep{blalock2020state}, is an interpolation between models that exist only at its endpoints: no pretrained
YOLOv6 of width 0.375 exists, and building one would mean pretraining it on COCO. Pruning is what provides real
operating points between the official sizes without that cost. The line is still a useful yardstick for how much
a pruned model gives up against what an in-between width might score, and by that yardstick the pruned models sit
below it.

\paragraph{Against the interpolated line.} Under our schedule the N--S line runs from 63.5 at 3.68 GMACs to 70.1
at 14.56, 0.61 points per GMAC. At 13.9 GMACs it predicts 69.7 and the pruned S scores 68.9; at 13.1 it predicts
69.2 against 67.8; at \SevenMacs{} it predicts \SevenLine{} against \SevenMap{}, so the pruned S models fall
0.8--\SevenGap{} points below it, and the gap widens with the budget (Table~\ref{tab:s}); forty recovery epochs do
not close it. The S--M line predicts 72.4 at the pruned M's 25.45 GMACs, 2.2 points (2.0 silenced) above it. On the
Orin's FP16 latency axis the picture is the same: interpolating between YOLOv6-N (63.5 at 2.14 ms) and S (70.1 at
3.95 ms), the pruned S models at 3.86 and 3.69 ms would need 69.8 and 69.2 mAP to reach the line and score 67.9 and
66.3, 1.9 and 2.9 points short, and the pruned M (70.4 at 7.26 ms) is 2.3 points below the S--M line. On the TX2,
where pruning saves more time, the gaps are 0.9 to 2.5 points for S and 2.2 for M (Figure~\ref{fig:tx2pareto}). These gaps bound what an in-between width trained under the same budget would have to
score to be the better choice; whether it would is an open question that only training one can answer.

\paragraph{Pruning a size too large does not pay.} The pruned M scores 70.4 at 7.26 ms and 138 mJ per image in FP16
on the Orin; the plain YOLOv6-S scores 70.1 at 3.95 ms and 71 mJ, about the same accuracy at half the latency and
energy (on the TX2, 43.0 against 22.3 ms and 648 against 340 mJ).
Pruning is worth it only within the gap below an official size, not as a way to shrink a larger one past it.

\paragraph{Resolution first.} At a matched latency, a smaller input costs less accuracy than pruning alone.
YOLOv6-N at $416{\times}416$ scores 62.0 on the full VOC2007 test, within 0.1 points of the pruned N at
$512{\times}512$ (62.1), and runs in 1.82 ms in FP16 on the Orin against 2.11 ms, 14\% faster (on the TX2 7.08
against 7.73 ms, 8\% faster). One size up on the TX2, YOLOv6-S at $416{\times}416$ scores 69.2 in 19.82 ms, 2.9 points
above the pruned S at $\rho = 0.7$ in the same time (66.3 in 19.56 ms). Pruning is therefore not a substitute for the input size; the next subsection shows what it adds on
top of it.

\paragraph{Where the gains are.} At the nano size alone, against its own unpruned model, the method buys 1.5\%
latency and 5\% energy per image on the Orin in FP16 and nothing in INT8, and about 6\% latency and 7\% energy on the
TX2 (8.23 to 7.73 ms, 107 to 99 mJ), for 1.4 mAP. Against the
alternative ways of pruning the same network to the same cost, the gain is large: on the TX2 iterative magnitude
pruning runs in 7.88 ms at 41.7 mAP and the best dynamic-gater mask in 7.88 ms at 57.2, against 62.1 in 7.73 ms for the static
gates.

\subsection{Pruning as a knob that composes with input size}
\label{sec:knobs}

\begin{figure}[t]
\centering
\includegraphics[width=\linewidth]{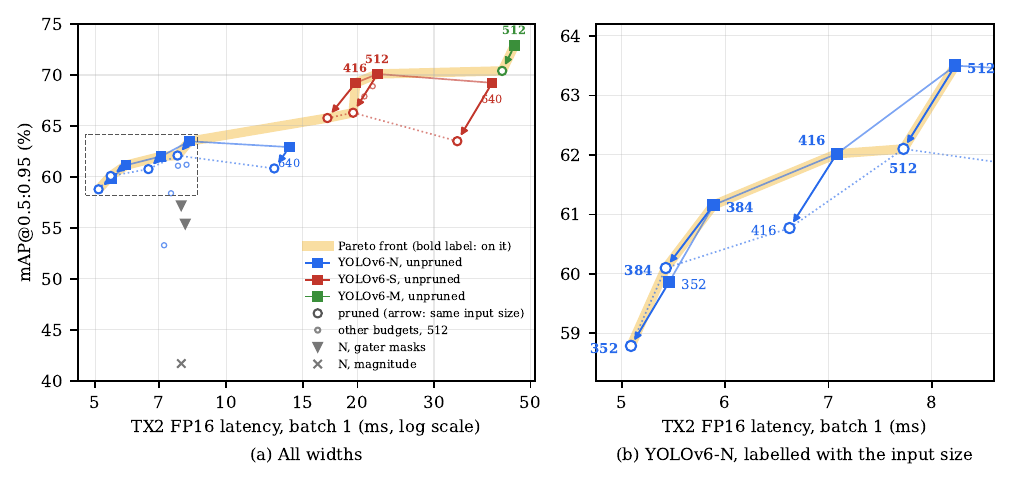}
\caption{Pruning moves every input size of YOLOv6-N about 6--8\% to the left for about one mAP point, which adds
points to the TX2 accuracy--latency front at 384 and 352 pixels but not at 416 or 512, where an unpruned model at a
smaller input is as good. (a) All measured combinations of width, pruning and input size, FP16, batch 1; squares:
unpruned YOLOv6-N, S and M connected across input sizes; circles: static-gate pruned models ($\rho = 0.8$ aligned for N,
$\rho = 0.7$ for S, $\rho = 0.8$ silenced for M), with an arrow from each unpruned model to its pruned counterpart at the
same input size; small circles: the other static budgets at $512{\times}512$; grey: dynamic-gater masks and iterative
magnitude pruning; the yellow band is the Pareto front. (b) The dashed box of (a), YOLOv6-N only, every point labelled
with its input size, bold when it is on the front. mAP@0.5:0.95 on the full VOC2007 test; every model was trained at
$512{\times}512$ and evaluated at the other sizes without retraining.}
\label{fig:tx2pareto}
\end{figure}

\begin{table}[t]
\centering
\small
\caption{Pruning on top of a smaller input on the Jetson TX2 (FP16, batch 1). For each width and input size, the
unpruned model and its pruned counterpart ($\rho = 0.8$ aligned for N, $\rho = 0.7$ for S, $\rho = 0.8$ silenced for M);
$\Delta$ is pruned minus unpruned at the same input size. mAP@0.5:0.95 on the full VOC2007 test (models trained at
$512{\times}512$, other sizes evaluated without retraining); latency is the host-to-host median, energy is board input
per image.}
\label{tab:stack}
\resizebox{\linewidth}{!}{%
\begin{tabular}{lrrrrrrrrrr}
\toprule
 & & \multicolumn{3}{c}{Unpruned} & \multicolumn{3}{c}{Pruned} & \multicolumn{3}{c}{$\Delta$} \\
\cmidrule(lr){3-5} \cmidrule(lr){6-8} \cmidrule(lr){9-11}
Width & Input & mAP & ms & mJ & mAP & ms & mJ & mAP & ms (\%) & mJ (\%) \\
\midrule
YOLOv6-N & 352 & 59.9 & 5.46 & 65 & 58.8 & 5.09 & 59 & -1.1 & -6.8 & -8.9 \\
YOLOv6-N & 384 & 61.2 & 5.89 & 72 & 60.1 & 5.43 & 66 & -1.1 & -7.9 & -9.0 \\
YOLOv6-N & 416 & 62.0 & 7.08 & 91 & 60.8 & 6.62 & 83 & -1.2 & -6.5 & -8.0 \\
YOLOv6-N & 512 & 63.5 & 8.23 & 107 & 62.1 & 7.73 & 99 & -1.4 & -6.1 & -7.4 \\
YOLOv6-N & 640 & 62.9 & 13.97 & 190 & 60.8 & 12.89 & 175 & -2.1 & -7.7 & -8.2 \\
\midrule
YOLOv6-S & 416 & 69.2 & 19.82 & 294 & 65.8 & 17.07 & 248 & -3.4 & -13.9 & -15.9 \\
YOLOv6-S & 512 & 70.1 & 22.25 & 340 & 66.3 & 19.56 & 291 & -3.8 & -12.1 & -14.4 \\
YOLOv6-S & 640 & 69.2 & 40.82 & 628 & 63.5 & 33.93 & 514 & -5.7 & -16.9 & -18.1 \\
\midrule
YOLOv6-M & 512 & 72.9 & 45.93 & 699 & 70.4 & 43.02 & 648 & -2.5 & -6.3 & -7.3 \\
\bottomrule
\end{tabular}}
\end{table}

Table~\ref{tab:stack} and Figure~\ref{fig:tx2pareto} put three deployment knobs together on the TX2, where pruning
saves the most time: the width
(N, S, M), pruning, and the input size, all in FP16 at batch 1, where the precision ladder ends on this device. Every
model was trained at $512{\times}512$; the other sizes are evaluated without retraining, which favours the training
size.

\paragraph{The savings add up.} For YOLOv6-N, at every input size from $352$ to $512$ the pruned model is 6.1--7.9\%
faster and uses 7.4--9.0\% less energy per image than the unpruned model at the same size, for 1.1--1.4 mAP. The
relative gain does not shrink as the input shrinks: pruning removes channels and a smaller input removes pixels, and
their savings multiply rather than compete. Pruned N at $352{\times}352$ (58.8 in 5.09 ms, 59 mJ per image) is the
fastest model we measured, 38\% faster and 45\% cheaper in energy than YOLOv6-N at $512{\times}512$, for 4.7 mAP.

\paragraph{Where pruning adds an operating point, and where resolution alone dominates.} Whether a pruned model is
worth deploying is decided by the unpruned model's own resolution curve ($512$, $416$, $384$, $352$), and there the
result is mixed. At the low end pruning adds points that resolution alone does not reach: pruned N at $384$ (60.1 in
5.43 ms) is both faster and 0.2 points more accurate than unpruned N at $352$ (59.9 in 5.46 ms), and pruned N at
$352$ extends the front below the fastest unpruned model. Higher up, resolution alone dominates: unpruned N at $384$
(61.2 in 5.89 ms) is faster and more accurate than pruned N at $416$ (60.8 in 6.62 ms), and pruned N at $512$
(62.1 in 7.73 ms) sits about 0.75 points below the line between unpruned N at $416$ and $512$, level with unpruned
N at $416$ (62.0), which is faster. Above the training size both lose: unpruned N at $640{\times}640$ is slower and
less accurate than at $512$ (62.9 in 13.97 ms), and pruning costs 2.1 points there. For YOLOv6-S the pruned model
($\rho = 0.7$) is 12--17\% faster and uses 14--18\% less energy at every size, the largest relative saving we
measured, but for 3.4--5.7 mAP; pruned S at $416$ (65.8 in 17.07 ms) and at $512$ (66.3 in 19.56 ms) are on the measured front between
YOLOv6-N at $512$ and YOLOv6-S at $416$, but 2.1 and 2.8 points below the line between those two.

\begin{table}[t]
\centering
\small
\caption{YOLOv6-N and its pruned model ($\rho = 0.8$, aligned) across input sizes on the Orin Nano Super, batch 1. mAP: on-device,
500 VOC2007 test images at the engine's input size (models trained at $512{\times}512$); latency: host-to-host median (ms);
energy: board input per image (mJ); $\Delta$: pruned minus unpruned at the same size and precision.}
\label{tab:orinstack}
\resizebox{\linewidth}{!}{%
\begin{tabular}{lrrrrrrrrrr}
\toprule
 & & \multicolumn{3}{c}{Unpruned} & \multicolumn{3}{c}{Pruned} & \multicolumn{3}{c}{$\Delta$} \\
\cmidrule(lr){3-5} \cmidrule(lr){6-8} \cmidrule(lr){9-11}
Precision & Input & mAP & ms & mJ & mAP & ms & mJ & mAP & ms (\%) & mJ (\%) \\
\midrule
FP16 & 352 & 61.1 & 1.49 & 19 & 60.7 & 1.47 & 18 & -0.4 & -1.8 & -4.4 \\
FP16 & 384 & 64.1 & 1.75 & 22 & 62.7 & 1.72 & 22 & -1.5 & -1.5 & -4.4 \\
FP16 & 416 & 63.4 & 1.82 & 24 & 63.2 & 1.79 & 23 & -0.2 & -1.7 & -4.7 \\
FP16 & 512 & 65.5 & 2.14 & 31 & 64.7 & 2.11 & 29 & -0.8 & -1.5 & -4.6 \\
\midrule
INT8 & 352 & 59.3 & 1.20 & 13 & 60.0 & 1.27 & 14 & 0.7 & +5.9 & +4.5 \\
INT8 & 384 & 62.1 & 1.31 & 15 & 59.6 & 1.40 & 16 & -2.5 & +7.0 & +3.3 \\
INT8 & 416 & 61.6 & 1.40 & 16 & 61.8 & 1.50 & 17 & 0.2 & +6.9 & +5.1 \\
INT8 & 512 & 62.7 & 1.60 & 19 & 62.6 & 1.71 & 20 & -0.1 & +6.7 & +5.5 \\
\bottomrule
\end{tabular}}
\end{table}

\begin{figure}[!tbp]
\centering
\includegraphics[width=\linewidth]{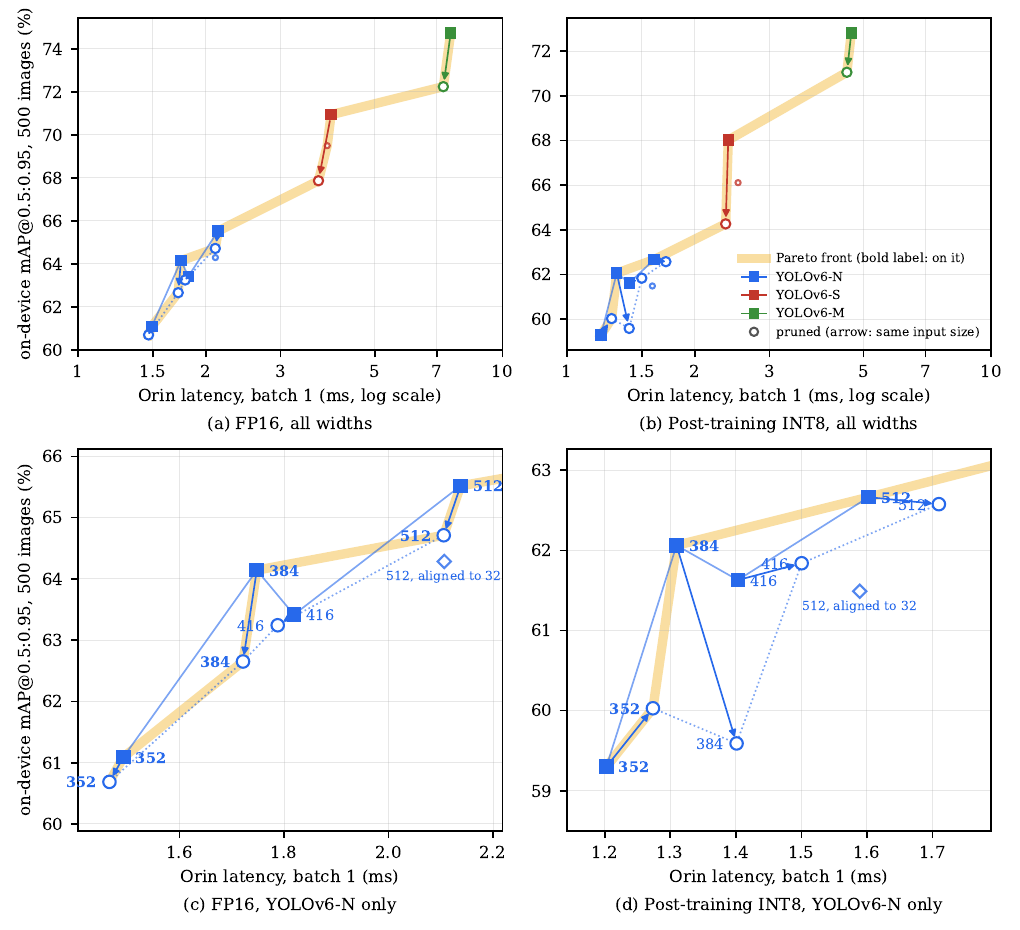}
\caption{YOLOv6 on the Orin Nano Super at batch 1: on-device mAP@0.5:0.95 over 500 VOC2007 test images against
host-to-host latency, in FP16 (a, c) and post-training INT8 (b, d); (c) and (d) zoom into YOLOv6-N. Squares: unpruned
YOLOv6-N, S and M (N connected across input sizes, labelled with the size); circles: static-gate pruned models
($\rho = 0.8$ aligned to 8 for N, $\rho = 0.7$ for S, $\rho = 0.8$ silenced for M), with an arrow from each unpruned model
to its pruned counterpart at the same input size; diamond: the nano mask aligned to 32 at $512{\times}512$; small circles:
the other static models at $512{\times}512$; the yellow band is the Pareto front, bold labels are on it. In FP16 every
arrow is short and points down: pruning moves N 0.02--0.03 ms left and lowers its mAP. In INT8 the aligned-to-8 arrows point
right: the pruned model is slower. Every model was trained at $512{\times}512$.}
\label{fig:orinpareto}
\end{figure}

\paragraph{On the Orin the knob is nearly flat.} Table~\ref{tab:orinstack} repeats the stacking on the Orin, in FP16
and post-training INT8, with on-device accuracy at each input size. In FP16 the pruned nano model is 1.5--1.8\% faster
and uses 4--5\% less energy per image than the unpruned one at every size from 352 to 512, for 0.2--1.5 points on the
500 images: the saving adds to the input size's at every size, as on the TX2, but it is a quarter as large, while the
input size itself removes up to 30\% of the latency (2.14 to 1.49 ms from 512 to 352). In INT8 the aligned-to-8
pruned model is 6--7\% slower than unpruned at every size, for the kernel reason of Section~\ref{sec:orin}; the
aligned-to-32 model removes that penalty at 512 (Table~\ref{tab:orin}). In the FP16 accuracy--latency plane each
pruned point sits 0.02--0.03 ms to the left of the unpruned model at the same size and below it in mAP, so it lies on the
front only by that margin, while one input size down saves 0.07--0.32 ms; in INT8 the aligned-to-8 pruned points are
off the front except at 352 (Figure~\ref{fig:orinpareto}).

\paragraph{Precision.} Every TX2 point is FP16, so pruning already composes with the first precision step, which is
the largest single gain on that device (1.5--1.8$\times$). On the Orin, where INT8 is native, INT8 is a further
1.3--1.6$\times$ over FP16 at batch 1, and pruning composes with it in latency only where the pruned widths suit the
INT8 kernels' 32-channel vectors: aligned to 8, the nano model and S at $\rho = 0.8$ are 5--7\% slower than unpruned
in INT8 while S at $\rho = 0.7$ and M happen to be 1--2\% faster; aligned to 32, the nano model ties the unpruned
engine.

The claim the measurements support is therefore narrow: pruning complements input-size reduction and precision, in
the sense that its savings add to theirs at every size we tried and, on the compute-bound TX2, it contributes points
on the accuracy--latency front where a smaller input alone does not reach; it does not replace a smaller input, which
at $416$ and $512$ on the TX2 and at every size on the Orin is as good or better on its own. How much pruning is
worth depends on how compute-bound the device is, and on a current edge GPU at batch 1 the answer for a nano detector
is a few percent.

\section{From dynamic gating to static masks: what did not work}
\label{sec:dynamic}

The static recipe above is the end point of a path that started from input-dependent gating. This section
reports that path, because each of its failures shaped a part of the recipe and because the measurement that
ended it, the cost of the gating network itself, is missing from most reports of dynamic channel gating.

\subsection{A gated YOLOv6 with a GaterNet}
\label{sec:dyntrain}

We attached a gating network to YOLOv6-N. The gater is a ResNet-18~\citep{he2016deep} without its classifier,
trained from scratch, followed by a bottleneck of two fully connected layers (128 hidden units with batch
normalization) that outputs one logit per gated channel, and the gates of Section~\ref{sec:method} are driven by
its logits rather than by per-channel parameters. In the first runs, each step used either the soft gate
$g_\alpha$ or the straight-through hard gate, each with probability one half, and the objective was the detection
loss plus a sparsity term on the mean gate value.

Training has two phases. In the first, the bias of the gater's output layer is set to $+3$ so that
every gate is open and the detector adapts to the target data intact ($\lambda = 1.25$). Two
practical points shaped this. A randomly initialized gater closes about half of the pretrained channels
at the first step, and in our runs the detector had not recovered after ten epochs. At $+3$, however,
the soft gate saturates at 1 and passes no gradient, so the gates cannot close. In the second phase we
therefore lower the bias by one, which keeps about 96\% of the gates open but restores the gradient, and
train with a stronger sparsity weight. The unconstrained penalty is
unstable at the scale this requires: with $\lambda = 40$ the open fraction fell from 92\% to 18\% within three
epochs and to 4\% by the end, and mAP@0.5 dropped to about 1\%. Once enough channels close, the
penalty keeps winning and the detector does not recover. This is where the budget form of
$\mathcal{L}_{\text{gate}}$ comes from. With $\rho = 0.6$ the detector reached only 4.0\% mAP@0.5 after three
epochs, and with $\rho = 0.8$ 30.0\%.

The last obstacle was a mismatch between training and inference. Evaluating the $\rho = 0.8$ model with
noise-free soft gates gave 47.7 mAP@0.5:0.95 on a 200-image subset, but only 16.6 with the hard gates
that deployment requires: half of the training steps used soft gates, and the training noise
is absent at inference. This is where the hard straight-through gate on every step and the noise annealed to
zero at 75\% of training come from; the first-round gated model uses them with $\rho = 0.8$ and $\lambda = 40$,
and all its second-phase runs start from the same first-phase checkpoint.

\paragraph{Schedule of the first round.} The baseline of this round is the official YOLOv6-N fine-tuned from
its COCO weights; the gated model uses the same architecture, initialization, hyperparameters and data
augmentation, with the gater trained from scratch, for \EpochsPOne{} epochs in the first phase and
\EpochsPTwo{} in the second (\EpochsTotal{} in total). The baseline was scheduled for 25 epochs; an assertion in
the upstream label assigner stopped it at epoch 17 on every resume, and we report its best checkpoint (epoch 15).
Both were trained at batch size 16 on the RTX 2080 Super Max-Q (8 GB). For Table~\ref{tab:main}, GPU latency is
batch-1 PyTorch inference under FP16 autocast on that GPU, median of 300 runs after warm-up, and CPU latency is
ONNX Runtime with 4 threads at batch 1, median of 100 runs.

\subsection{Static masks from gate statistics}

For a deployment we ran the trained gater over $N = \CalibN{}$ calibration images sampled from the training set and
recorded, for every channel, the fraction of images in which it is open, $f_i \in [0, 1]$. Channel $i$ is kept
if $f_i > \tau$; $\tau = 0$ removes only channels that never opened, and larger $\tau$ trades accuracy for
computation. The mask is then removed physically as in Section~\ref{sec:method}.

\begin{table}[t]
\centering
\small
\caption{VOC2007 test. MACs and parameters of the deployed network (dynamic rows include the gater). Latency is the batch-1 median; GPU: RTX 2080 Super Max-Q, FP16 autocast; CPU: ONNX Runtime, 4 threads. $^\star$ selected on a held-out training subset (largest $\tau$ within 1 point of the dynamic model).}
\label{tab:main}
\resizebox{\linewidth}{!}{%
\begin{tabular}{lrrrrrrr}
\toprule
Model & Closed (\%) & mAP & mAP$_{50}$ & GMACs & Params (M) & GPU (ms) & CPU (ms) \\
\midrule
YOLOv6-N (baseline) & -- & 61.5 & 82.8 & 3.68 & 4.63 & 6.52 & 18.7 \\
\midrule
Gated $\rho=0.80$, hard gates, dynamic & -- & 50.8 & 72.4 & 13.23 & 42.76 & 11.42 & -- \\
\quad static $\tau=0$ & 4 & 48.1 & 70.3 & 3.58 & 4.34 & 5.76 & 20.8 \\
\quad static $\tau=0.01$ & 6 & 52.7 & 75.6 & 3.53 & 4.17 & 5.88 & 20.4 \\
\quad static $\tau=0.05$ & 8 & 52.8 & 75.7 & 3.47 & 4.02 & 5.85 & 21.3 \\
\quad static $\tau=0.1$ & 10 & 53.6 & 76.3 & 3.42 & 3.89 & 7.28 & 23.1 \\
\quad static $\tau=0.2$ & 12 & 53.7 & 75.9 & 3.34 & 3.68 & 7.13 & 24.9 \\
\quad static $\tau=0.3$ & 14 & 53.3 & 75.5 & 3.28 & 3.54 & 6.31 & 23.1 \\
\quad static $\tau=0.5$$^\star$ & 18 & 53.3 & 75.5 & 3.15 & 3.22 & 5.96 & 20.4 \\
\bottomrule
\end{tabular}}
\end{table}

\begin{figure}[t]
\centering
\includegraphics[width=\linewidth]{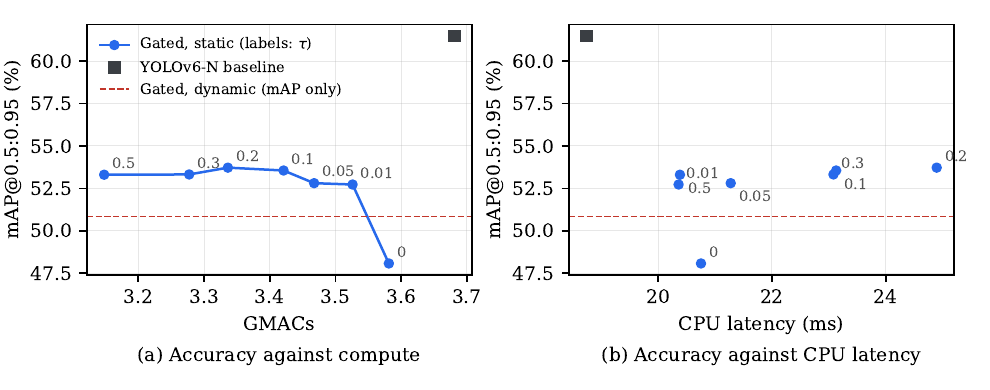}
\caption{Every static mask derived from the dynamic gater's statistics beats the dynamic model it comes from, but
all stay at least 7.8 points below the baseline and none is faster on the CPU. Accuracy against (a) compute and (b) CPU
latency, labels giving the threshold $\tau$; the dashed line marks the dynamic model's accuracy, which with its
gater costs \DynMacs{} GMACs, outside the plotted range.}
\label{fig:tradeoff}
\end{figure}

Table~\ref{tab:main} lists the baseline, the dynamic gated model with its gater, and the static
pruned models for several thresholds. The gated model is well behind the baseline before any pruning:
the dynamic model scores \DynMap{} mAP@0.5:0.95 against \BaseMap{}. Static masks recover part of that,
because they replace a noisy per-image decision with a stable one; every threshold from $\tau = 0.01$ up
scores above the dynamic model. The selection rule picks $\tau = \BestTau{}$, which closes \BestClosed{} of
the gates, removes \BestMacsRed{} of the MACs and 30\% of the parameters, and scores \BestMap{}. The
numerical checks hold throughout: no threshold changes the output by more than $8.1 \times 10^{-4}$ pixels after
physical removal.

The compute saving does not become a CPU speedup. The pruned networks have irregular channel counts,
and ONNX Runtime's CPU kernels are slower on them than on the original widths, so CPU latency rises from
\BaseCpu{} to \BestCpu{} ms. On the GPU the best model is faster (\BestGpu{} vs \BaseGpu{} ms), but at
batch 1 a nano detector is launch-bound and these timings vary by about a millisecond between thresholds.
At \BestMacsRed{} fewer MACs for an 8-point loss, this is not a competitive trade-off against simply
using a smaller detector, and we do not claim it is one.

\subsection{Fine-tuning after removal, and a pruning baseline}

\begin{table}[t]
\centering
\small
\caption{VOC2007 test. Pruned models before and after 10 epochs of fine-tuning, and global L2-magnitude pruning (DepGraph) of the baseline to the same MACs with the same fine-tuning. Latency as in Table~\ref{tab:main}.}
\label{tab:ft}
\resizebox{\linewidth}{!}{%
\begin{tabular}{lrrrrrr}
\toprule
Model & mAP & mAP after FT & GMACs & Params (M) & GPU (ms) & CPU (ms) \\
\midrule
YOLOv6-N baseline & 61.5 & -- & 3.68 & 4.63 & 6.06 & 18.3 \\
\quad +10 epochs & 63.5 & -- & 3.68 & 4.63 & 5.44 & 18.1 \\
Gated mask $\tau=0$ (4\% closed) & 48.1 & -- & 3.58 & 4.34 & -- & -- \\
Gated mask $\tau=0.1$ (10\% closed) & 53.6 & -- & 3.42 & 3.89 & -- & -- \\
Gated mask $\tau=0.2$ (12\% closed) & 53.7 & 56.2 & 3.34 & 3.68 & 5.84 & 19.8 \\
Gated mask $\tau=0.3$ (14\% closed) & 53.3 & -- & 3.28 & 3.53 & -- & -- \\
Gated mask $\tau=0.5$ (18\% closed) & 53.3 & 55.4 & 3.15 & 3.22 & 5.97 & 19.6 \\
\quad magnitude (DepGraph) at same MACs & -- & 41.9 & 3.10 & 4.09 & 5.63 & 16.0 \\
Gated mask $\tau=0.7$ (22\% closed) & 50.8 & 53.9 & 3.01 & 2.91 & 5.73 & 19.6 \\
\quad magnitude (DepGraph) at same MACs & -- & 4.0 & 2.92 & 3.85 & 5.44 & 15.6 \\
Gated mask $\tau=0.9$ (29\% closed) & 42.3 & 49.9 & 2.73 & 2.40 & 5.72 & 17.8 \\
\quad magnitude (DepGraph) at same MACs & -- & 1.5 & 2.73 & 3.71 & 5.29 & 15.0 \\
\bottomrule
\end{tabular}}
\end{table}

Pruning pipelines fine-tune after removal, and the results above are without it. Table~\ref{tab:ft}
adds 10 epochs of fine-tuning (learning rate 0.001, cosine, the same augmentation) to each pruned
model, extends the sweep to thresholds that close more channels, and compares against global
$L_2$-magnitude channel pruning of the baseline with DepGraph~\citep{fang2023depgraph} to the same
MACs, fine-tuned identically. The unmodified baseline is given the same 10 extra epochs so that the
comparison does not reward fine-tuning itself; this is the 63.5 reference used throughout the paper.
Fine-tuning recovers part of what pruning costs: 1.3 to 7.6 points, most for the most aggressive mask.
Against the baseline given the same extra epochs, the fine-tuned gated models sit 7.3 points
below at 9\% fewer MACs ($\tau = 0.2$), 8.1 below at 14\% fewer ($\tau = 0.5$), 9.6 below at 18\%
fewer ($\tau = 0.7$) and 13.6 below at 26\% fewer ($\tau = 0.9$). Magnitude pruning to the same MACs fares far worse under the same
fine-tuning: 41.9 at 16\% fewer MACs, and a collapse to 4.0 and 1.5 at 21\% and 26\%, where the
gated masks keep 53.8 and 49.9. The learned gates were therefore already a far better importance signal than
weight magnitude for this architecture, but they did not make the pruned detector competitive with the
unpruned one. (DepGraph is normally run iteratively with longer recovery; our single-shot setting with 10
epochs is the same budget the gated models received, and the iterated version of Table~\ref{tab:v2} does no
better.) Latency moves little in either direction: at batch 1 on the 2080 the eager PyTorch
GPU times stay within 5.3--6.1 ms for all models, and CPU times within 15--20 ms, with the pruned
networks' irregular channel counts cancelling their lower MAC counts. (The baseline row is measured by
the same script and under the same conditions as the pruned models; the 0.6 ms between the two
unpruned rows is run-to-run spread, not an architectural difference.)

\paragraph{Searching the second-phase recipe.} The second phase has five knobs: the budget weight
$\lambda$, the budget $\rho$, the learning rate, the choice of gate gradient and the fraction of training
over which the gate noise anneals. To check that the hand-tuned recipe is not simply a poor point, we
ran a 12-trial Optuna~\citep{akiba2019optuna} search over all five ($\lambda \in [10, 80]$,
$\rho \in \{0.6, 0.7, 0.8\}$, learning rate in $[0.001, 0.006]$, saturating or bounded gate gradient,
annealing over the first half or three quarters), each trial a six-epoch second phase from the same
open-gate checkpoint, scored by the mAP of the static mask at $\tau = 0.5$ on 1{,}000 validation
images with a penalty above 3.2 GMACs. The landscape is bimodal in $\lambda$: with $\lambda \le 15$
nothing closes (62.6--63.1 mAP at the full 3.68 GMACs), and with $\lambda \ge 50$ at $\rho = 0.7$
the detector collapses (18.5--22.6 mAP at 2.4--2.5 GMACs). The best trial ($\lambda = 73$,
$\rho = 0.8$, learning rate 0.0044, bounded gradient, annealing over the first half) reaches 49.8 mAP
at 3.02 GMACs before fine-tuning, below the 53.3 at 3.15 GMACs of the full-length recipe in
Table~\ref{tab:ft}. A short-budget search does not find a better operating point; the narrow band
of $\lambda$ that closes channels without collapsing is a property of the budget loss, not of our
tuning.

\subsection{The cost of dynamic gating}

The gating network alone costs \GaterMacs{} GMACs, or \GaterRatio{} times the cost of YOLOv6-N (\BaseMacs{} GMACs). The full
gated detector costs \DynMacs{} GMACs, approximately 3.6 times the baseline cost, and its GPU latency is \DynGpu{} ms
compared with \BaseGpu{} ms for the baseline. Even if every gate closed, the detector
part could not save more than it costs to run the gater, so input-dependent gating at this resolution
cannot speed up a nano-scale model. The edge device makes it worse: the GaterNet alone (ResNet-18 trunk and
bottleneck, BatchNorm folded) takes \TxGater{} ms in FP16 on the TX2, \TxGaterRatio{} times the whole YOLOv6-N
engine (Table~\ref{tab:tx2}), so the dynamic model would need at least \TxDyn{} ms per frame against 8.23 ms for
the detector alone, before any gate closes. A low-resolution glimpse for the gater, as in the original
GaterNet, is the obvious change, but it would have to cut the gater's cost by more than an order of
magnitude to matter. The Orin narrows the ratio but does not close it: the GaterNet takes \OrinGater{} ms in FP16,
\OrinGaterRatio{} times the \OrinN{} ms of the whole YOLOv6-N engine (Table~\ref{tab:orin}), and 1.25 ms in INT8
against 1.60 ms, so a dynamic model would still need about twice the detector's time before any gate closes.

\subsection{Post-training quantization of the gater masks}
\label{sec:dynquant}

\begin{table}[t]
\centering
\small
\caption{Quantization on VOC2007 test, TensorRT 11.5.0.63. Each TensorRT cell: mAP@0.5:0.95 / batch-1 median latency in ms. INT8 and FP8 are post-training with entropy calibration on 512 training images. W8/W4 are simulated per-channel weight-only quantization (accuracy only). The RTX 2080 INT8 column is omitted: the calibration step exhausted that machine's memory for all but two models.}
\label{tab:quant}
\resizebox{\linewidth}{!}{%
\begin{tabular}{lrrrrrrrrr}
\toprule
Model & \multicolumn{2}{c}{Weight-only (sim.)} & \multicolumn{3}{c}{RTX 2080 Super (Turing)} & \multicolumn{4}{c}{RTX 5090 (Blackwell)} \\
\cmidrule(lr){2-3} \cmidrule(lr){4-6} \cmidrule(lr){7-10}
 & W8 & W4 & FP32 & FP16 & INT8 & FP32 & FP16 & INT8 & FP8 \\
\midrule
YOLOv6-N & 60.6 & 0.1 & 61.5 / 2.04 & 61.5 / 1.00 & -- & 61.5 / 0.64 & 61.4 / 0.34 & 58.5 / 0.37 & 0.0 / 0.41 \\
YOLOv6-N +10 ep & 62.6 & 0.1 & 63.5 / 2.03 & 63.5 / 1.00 & -- & 63.5 / 0.64 & 63.3 / 0.35 & 59.6 / 0.30 & 0.0 / 0.41 \\
Gated $\tau=0.5$ +FT & 54.9 & 0.0 & 55.4 / 1.88 & 55.4 / 1.24 & -- & 55.4 / 0.52 & 55.4 / 0.27 & 52.9 / 0.29 & 0.0 / 0.33 \\
Gated $\tau=0.7$ +FT & 53.2 & 0.1 & 53.8 / 1.82 & 53.8 / 1.28 & -- & 53.9 / 0.60 & 50.9 / 0.27 & 51.3 / 0.31 & 0.0 / 0.32 \\
Gated $\tau=0.9$ +FT & 49.3 & 0.0 & 49.9 / 1.75 & 49.9 / 0.96 & -- & 49.9 / 0.48 & 49.9 / 0.27 & 47.7 / 0.30 & 0.0 / 0.32 \\
Magnitude @0.5 +FT & 40.1 & 0.0 & 41.9 / 1.89 & 41.9 / 0.97 & -- & 41.9 / 0.53 & 41.9 / 0.26 & 38.7 / 0.30 & 0.0 / 0.31 \\
Magnitude @0.7 +FT & 4.0 & 0.0 & 4.0 / 1.83 & 4.0 / 0.94 & 3.9 / 1.07 & 4.0 / 0.51 & 4.0 / 0.26 & 3.7 / 0.30 & 0.0 / 0.34 \\
Magnitude @0.9 +FT & 1.5 & 0.0 & 1.5 / 1.77 & 1.5 / 0.96 & 1.4 / 0.88 & 1.5 / 0.49 & 1.5 / 0.26 & 1.4 / 0.30 & 0.0 / 0.33 \\
\bottomrule
\end{tabular}}
\end{table}

Quantization is the other standard route to edge efficiency, and the two should compose: fewer
channels and cheaper arithmetic. Table~\ref{tab:quant} builds TensorRT engines in FP32, FP16, INT8
and, on Blackwell, FP8 (both post-training, with entropy calibration) for the baseline and for the
fine-tuned masks of Table~\ref{tab:ft}, on the laptop Turing GPU and on the RTX 5090, and reports accuracy and batch-1
latency. Simulated per-channel weight-only INT8 and INT4 show how much accuracy survives lower weight
precision without claiming a speedup, since no inference kernels exist for 4-bit convolutions on this
hardware. We do not evaluate binary networks, which are a different architecture trained from scratch
rather than a quantization of an existing detector.

\paragraph{Quantization alone.} FP16 is free: on both GPUs it is within 0.2 points of FP32 for every
model but one and halves the latency (2.0 to 1.0 ms on the 2080, 0.64 to 0.34 ms on the 5090). The
exception is the $\tau = 0.7$ gated model on the 5090, which loses 3 points in FP16 while the same ONNX
graph loses nothing on the 2080; we attribute it to a layer that overflows under one GPU's kernel
selection and did not chase it. Post-training INT8 costs 2.2--3.9 points (61.5 to 58.5 for the
baseline, 63.5 to 59.6 for the fine-tuned baseline, 49.9 to 47.7 for the $\tau = 0.9$ model) and is no
faster than FP16 at batch 1 (0.30 against 0.27--0.35 ms): a 3.7 GMAC network at this batch size is
bound by launch overhead, not arithmetic. FP8 engines build on the 5090 but score zero for every model,
including the unmodified baseline, so the failure is in our ONNX Runtime QDQ export path for
\texttt{float8e4m3fn} and not in the models; we report it as an unresolved tooling result rather than
omit the column. Simulated 8-bit weights cost 0.5--1.8 points, more for the magnitude-pruned models,
and per-channel 4-bit weights collapse every model to zero, so 4-bit would need quantization-aware
training or group-wise scales.

\paragraph{Combined with pruning.} TensorRT is where the pruned networks first showed a latency gain,
which eager PyTorch (Table~\ref{tab:ft}) did not: on the 5090 the $\tau = 0.9$ model runs in 0.48 ms
FP32 and 0.27 ms FP16 against 0.64 and 0.34 for the baseline, 21--25\% faster at 26\% fewer MACs. On the
2080 the gain is smaller or negative: the $\tau = 0.9$ FP16 engine is 4\% faster than the baseline's,
but the $\tau = 0.5$ and $0.7$ engines are 24--28\% slower than it in FP16 despite 14--18\% fewer MACs,
because their channel counts are no longer multiples of eight and the tensor-core kernels pad them, which is
what led to the aligned masks of Section~\ref{sec:method}. In accuracy these masks and post-training INT8
compose in the wrong direction: the fine-tuned baseline in INT8 (59.6 at 0.30 ms) beats
every gater mask at any precision at the same or lower latency, and FP16 alone (63.3 at 0.35 ms)
beats pruning plus FP16 ($\tau = 0.9$, 49.9 at 0.27 ms) by 13 points for 0.08 ms. With masks this lossy,
quantization alone was the better route to edge latency; the static recipe and quantization-aware training of
Sections~\ref{sec:v2} and~\ref{sec:s} are what changed that.

\subsection{Improving the gater, and why static gates win}
\label{sec:whystatic}

Before replacing the gater we tried to improve it, with the changes evaluated one at a time against a control
that reruns the first-round recipe under the 15-epoch, batch-32 schedule of Section~\ref{sec:v2} (bottom of
Table~\ref{tab:v2}; the control lands where Table~\ref{tab:ft} did, 55.4 after fine-tuning at $\tau = 0.5$, so the
two schedules are comparable). Each change helps a little: the gradual budget is worth 0.6 points at
$\tau = 0.5$ and 0.4 at $\tau = 0.7$, distillation from the open-gate model during fine-tuning another 0.7, and
distillation during the second phase 0.5 more, 1.8 points over the control in total at 1\% fewer MACs. (A first
version of the distillation loss applied the soft-target cross-entropy to the head's class
probabilities rather than its logits, which made it a near-constant 20 ln 2; the rows reported use the
corrected loss.) At a tighter budget the gater's best mask reached 54.4 at 2.90 GMACs before fine-tuning (56.2 after), against 58.2
(58.4 after) for the static gates at 2.93.

Static gates closed the remaining gap at once, 5.3 points before fine-tuning at the same budget. The reason is not the
Taylor initialization alone, since every gate starts open; it is that a static gate is trained by the detection
loss on the network that will be deployed, while the dynamic gater must map each image to a mask through a
9.5 GMAC network trained from scratch, and the static mask then derived from its statistics is a compromise
over images that no single training step ever optimized. The ingredients that survive in the static recipe,
the budget loss, the hard straight-through gate with annealed noise, the gradual budget and the exact removal,
all came from making the dynamic gater train; the gater itself did not survive.

\section{Scene-specific masks on ROAD-SEC}
\label{sec:roadsec}

The premise of gating for fixed cameras is that each camera needs a different subset of the network.
ROAD-SEC lets us test it. We apply the static recipe of Section~\ref{sec:v2} to it, once on all cameras and once
per camera, and compare with the masks that the dynamic gater of Section~\ref{sec:dynamic} gives on the same data.

\paragraph{Protocol.} The unpruned reference is YOLOv6-N fine-tuned from COCO on all ROAD-SEC training frames for
25 epochs (73.1 mAP@0.5:0.95 on the test frames, 69.6--83.5 per camera); it is also the distillation teacher. All
runs start from the same open-gate checkpoint, the first phase of the gated model below.
\emph{Global:} Taylor-initialized static gates on all training frames, the gradual budget to $\rho = 0.8$ over
15 epochs at batch 32 with distillation from the open-gate model, the mask aligned to eight with silenced
reopened channels, and 20 epochs of distilled recovery, the best epoch chosen on the validation split.
\emph{Per camera:} the same on one camera's training frames, with the Taylor initialization measured on them and the
epoch count and budget hold scaled so that each run takes as many iterations and the same budget schedule as the
global run (89 to 258 epochs); recovery runs 20 epochs on the camera's frames and is selected on its validation
frames. Two comparisons isolate what the per-camera runs gain: the unpruned detector fine-tuned for the same 20
epochs on each camera, and a control that repeats each per-camera second phase exactly but with the budget at 1, so
that nothing is pushed closed (at most 0.02\% of the gates close on their own). Every model is tested on the
camera's test frames; Table~\ref{tab:cross} tests each per-camera model on every camera.

\begin{table}[t]
\centering
\small
\caption{ROAD-SEC test, mAP@0.5:0.95 per camera with static gates. Unpruned: the unmodified detector, the same detector fine-tuned for 20 epochs on that camera's frames, and the control that runs the per-camera second phase below with the budget at 1 (same initialization, iterations and distillation, nothing pushed closed); static, global: one static-gate model trained and recovered on all training frames; static, own camera: static gates trained on that camera's training frames (Taylor initialization, gradual budget to $\rho = 0.8$, as many iterations as the global run), aligned, before and after 20 epochs of recovery on its frames, tested on that camera. Gater: the comparison from the dynamic gater, its own-camera mask at $\tau = 0.5$ without recovery. $-$MACs: MAC reduction against the unpruned 3.68 GMACs (\%).}
\label{tab:scene}
\resizebox{\linewidth}{!}{%
\begin{tabular}{lrrrrrrrrr}
\toprule
 & \multicolumn{3}{c}{Unpruned} & \multicolumn{2}{c}{Static, global} & \multicolumn{2}{c}{Static, own camera} & \multicolumn{2}{c}{Gater, own camera} \\
\cmidrule(lr){2-4} \cmidrule(lr){5-6} \cmidrule(lr){7-8} \cmidrule(lr){9-10}
Camera & as trained & camera FT & camera, budget 1 & mAP & $-$MACs & before $\to$ after & $-$MACs & mAP & $-$MACs \\
\midrule
cam 1 & 74.6 & 76.1 & 79.0 & 74.9 & 10 & 79.4 $\to$ 79.1 & 10 & 65.3 & 32 \\
cam 2 & 78.6 & 79.5 & 82.1 & 78.8 & 10 & 82.0 $\to$ 82.1 & 9 & 74.2 & 31 \\
cam 3 & 83.5 & 83.9 & 85.6 & 83.3 & 10 & 86.0 $\to$ 85.8 & 10 & 81.2 & 36 \\
cam 4 & 72.0 & 72.4 & 75.2 & 71.7 & 10 & 75.1 $\to$ 75.0 & 10 & 63.0 & 28 \\
cam 5 & 69.6 & 69.9 & 73.6 & 69.3 & 10 & 73.5 $\to$ 73.5 & 10 & 61.2 & 27 \\
cam 6 & 74.3 & 74.9 & 79.0 & 73.9 & 10 & 79.0 $\to$ 78.5 & 10 & 68.5 & 28 \\
cam 7 & 70.0 & 69.8 & 73.8 & 68.8 & 10 & 73.6 $\to$ 73.0 & 10 & 52.4 & 27 \\
\midrule
all cameras & 73.1 & -- & -- & 72.8 & 10 & -- & -- & 63.9$^\dagger$ & 27 \\
\bottomrule
\end{tabular}}
\par\smallskip
{\footnotesize $^\dagger$ global gater mask at $\tau = 0.5$ on all test frames.}
\end{table}

\begin{table}[t]
\centering
\small
\caption{ROAD-SEC at several budgets, test mAP@0.5:0.95. Global: one model or mask for all cameras, scored on all test frames; own camera: per-camera models or masks, each scored on its own camera, mean over the seven cameras (and range of the per-camera MAC reduction). Static gates are recovered for 20 epochs (per camera, on that camera); the gater's masks are not. Unmodified detector: 73.1 on all frames, 74.6 mean over cameras; the same detector trained per camera without pruning (control): 78.3.}
\label{tab:scenerho}
\begin{tabular}{lrrrr}
\toprule
 & \multicolumn{2}{c}{Global} & \multicolumn{2}{c}{Own camera} \\
\cmidrule(lr){2-3} \cmidrule(lr){4-5}
Model & $-$MACs (\%) & mAP & $-$MACs (\%) & mAP \\
\midrule
Static gates, $\rho = 0.8$ & 10 & 72.8 & 9--10 & 78.1 \\
Static gates, $\rho = 0.7$ & 16 & 72.4 & 16--17 & 78.0 \\
Static gates, $\rho = 0.6$ & 24 & 71.9 & 24--27 & 77.7 \\
\midrule
Gater masks, $\tau = 0.3$ & 21 & 64.7 & 23--32 & 67.5 \\
Gater masks, $\tau = 0.5$ & 27 & 63.9 & 27--36 & 66.5 \\
Gater masks, $\tau = 0.7$ & 34 & 61.6 & 30--39 & 65.3 \\
Gater masks, $\tau = 0.9$ & 45 & 54.3 & 37--46 & 62.6 \\
\bottomrule
\end{tabular}
\end{table}

\begin{table}[t]
\centering
\small
\caption{Cross-camera transfer of the per-camera static-gate models ($\rho = 0.8$, after recovery on their camera), mAP@0.5:0.95 on ROAD-SEC test. Rows: camera the model was pruned and recovered on; columns: tested on; diagonal: its own camera; last column: MAC reduction (\%). Bottom row: the global static model.}
\label{tab:cross}
\begin{tabular}{lrrrrrrrr}
\toprule
Model $\backslash$ test & cam 1 & cam 2 & cam 3 & cam 4 & cam 5 & cam 6 & cam 7 & $-$MACs \\
\midrule
cam 1 & 79.1 & 72.3 & 79.4 & 55.4 & 54.9 & 61.4 & 47.7 & 10 \\
cam 2 & 68.8 & 82.1 & 80.9 & 50.3 & 51.0 & 59.6 & 48.6 & 9 \\
cam 3 & 70.5 & 75.1 & 85.8 & 56.5 & 54.0 & 63.7 & 51.2 & 10 \\
cam 4 & 69.9 & 68.7 & 77.9 & 75.0 & 64.5 & 64.1 & 55.1 & 10 \\
cam 5 & 71.2 & 69.3 & 77.3 & 63.0 & 73.5 & 66.0 & 52.6 & 10 \\
cam 6 & 66.4 & 71.1 & 78.6 & 61.4 & 61.7 & 78.5 & 54.7 & 10 \\
cam 7 & 69.2 & 74.6 & 80.6 & 61.6 & 56.5 & 64.0 & 73.0 & 10 \\
\midrule
global & 74.9 & 78.8 & 83.3 & 71.7 & 69.3 & 73.9 & 68.8 & 10 \\
\bottomrule
\end{tabular}
\end{table}

\paragraph{One static mask for all cameras is nearly free.} The global static model (Table~\ref{tab:scene}) removes 10\% of the MACs (16\% of
the gates after alignment) and scores 72.8 on all test frames against 73.1, within $-1.2$ to $+0.3$ points of the
unpruned detector on every camera; before recovery it already scores 72.6. The 16\% of the gates that the budget closes account for fewer MACs here than on VOC (12\%), so we repeated both
runs at $\rho = 0.7$ and $0.6$ (Table~\ref{tab:scenerho}). The global static model then removes 16\% of the MACs at
72.4 and 24\% at 71.9, 0.7 and 1.2 points below the unpruned detector. At matched cost the gater's global masks are
far behind: they score 64.7 at 21\% fewer MACs and 63.9 at 27\%, about 64.3 by interpolation at the 24\% of the
$\rho = 0.6$ static model, 7.6 points below it. The gater's masks were not recovered, but the 3-epoch camera fine-tune
of Table~\ref{tab:sceneft} lifts its own-camera masks only to a mean of 69.0 (27--36\% fewer MACs), where the static
per-camera models at 24--27\% fewer MACs average 77.7. ROAD-SEC can drop a quarter of YOLOv6-N for about a point.

\paragraph{Per-camera masks do not remove more; per-camera training helps every camera.} At the same budget a
camera's own static gates remove the same share of the network as the global ones (9.2--10.0\% of the MACs at
$\rho = 0.8$, 16--17\% at $0.7$ and 24--27\% at $0.6$, against 10, 16 and 24\% for the global model), so on
ROAD-SEC the scene-specific part of the mask does not buy compute. The per-camera models are nevertheless the most
accurate on their own camera: 73.0--85.8, 2.3--4.5 points above the unmodified detector, 2.5--4.6 above the global
static model and 1.9--3.6 above the detector fine-tuned for 20 epochs on the camera. The control shows where that gain comes from: the same per-camera second phase with the budget at 1
scores 73.6--85.6, and the pruned per-camera models are within $-0.8$ to $+0.2$ points of it. The gain is from training
on the camera for as many iterations as the global run, far longer than the 20-epoch fine-tune, not from the camera's
mask; on top of that specialization, the static gates remove a tenth of the MACs for at most 0.8 points and a quarter
($\rho = 0.6$, own-camera 72.4--85.7, 2.2--4.2 above the unmodified detector) for at most 1.4. The cost is
generality: tested on the other cameras, a per-camera model loses 2 to 21 points against the global static model at
$\rho = 0.8$ and 3 to 26 at $\rho = 0.6$,
most on cameras 4, 5 and 7 (Table~\ref{tab:cross}), so a per-camera model is only usable on the camera it was built
for.

\paragraph{The dynamic gater on ROAD-SEC.} The original study derived masks from the gate statistics of the dynamic
gater (Section~\ref{sec:dynamic}), trained on all cameras with the first-round recipe. Masks are derived from the
final model of the second phase, not from the best-validation checkpoint: on ROAD-SEC the best validation epoch was
the second, before the budget had closed any gate (99.8\% of gates open), and masks from that checkpoint remove
nothing. The final model meets the budget (mean open rate 0.79, gate frequencies bimodal: 433 of 5{,}689 gates open in
fewer than 10\% of frames, 3{,}635 in more than 90\%). The dynamic gated model trails the unmodified detector by 3.0--16.7
points per camera. Its global mask at $\tau = 0.3$ removes 21\% of the MACs at 64.7 over all test frames, and at
$\tau = 0.5$ 27\% at 63.9. Camera-specific masks remove more of the network than the global mask at the same threshold,
for about the same accuracy on their own camera: at $\tau = 0.3$ they remove 23--32\% of the MACs against 21\%, within
$-1.4$ to $+1.5$ points of the global mask on that camera; at $\tau = 0.5$, 27--36\% against 27\% (Table~\ref{tab:scene},
last columns), within $-2.3$ to $+1.0$ points. The largest effect is camera 3, 32\% fewer MACs at 81.5 against 83.5 for
the unmodified detector ($\tau = 0.3$), where the global mask removes 21\% at 80.6; for cameras 4, 5 and 7 the own mask
removes only 0--4 points more than the global one. At $\tau = 0.7$ a gater mask calibrated on one camera transfers to
the others with small losses, and on most cameras another camera's mask scores as well as or better than the camera's
own, partly because the own mask often removes more (30--39\% of the MACs); only camera 7's mask is worse everywhere, by
3--9 points on the other cameras. Gater masks calibrated on a camera's clear-weather frames only (at $\tau = 0.7$,
21--30\% of the gates closed) are within 1.5 points of masks calibrated on all its conditions when tested on its rain,
dawn or snow frames, in either direction. A second gater run with a term pushing each gate's batch-mean open rate
toward 0 or 1 and a non-saturating gate gradient (a plain sigmoid surrogate on logits bounded to $[-4, 4]$) trained to a
higher peak (70.2 at epoch 6) but fell to 57.7 by the final epoch as the noise annealed and the gates hardened, and its
masks were no better (64.0 at $\tau = 0.3$).

The gater's masks did save more compute per camera, but at 2.3 to 17.6 points of accuracy on their own camera. Table~\ref{tab:sceneft}
fine-tunes, for three epochs on one camera's training frames, both the model pruned with that camera's gater mask
and the unmodified detector. Specialization helps the pruned model (0.5 to 4.8 points) and barely moves the baseline,
but the camera-specific gater models end 2 to 12.5 points below the unmodified detector at 27--36\% fewer MACs, the
best case camera 3, two points behind at 36\% fewer MACs. The static gates reverse the sign of that comparison, at a
smaller saving.

\begin{table}[t]
\centering
\small
\caption{Per-camera specialization on ROAD-SEC: 3 epochs of fine-tuning on one camera's training frames, evaluated on its test frames (mAP@0.5:0.95). Pruned: the model from that camera's mask at $\tau=0.5$; baseline: the unmodified detector.}
\label{tab:sceneft}
\resizebox{\linewidth}{!}{%
\begin{tabular}{lrrrrrr}
\toprule
Camera & Frames (train/test) & Closed (\%) & GMACs & Pruned before $\to$ after & Baseline before $\to$ after & Gap after \\
\midrule
cam 1 & 536/60 & 26 & 2.49 & 65.3 $\to$ 70.1 & 74.6 $\to$ 74.8 & -4.7 \\
cam 2 & 945/105 & 23 & 2.55 & 74.2 $\to$ 75.5 & 78.6 $\to$ 78.7 & -3.2 \\
cam 3 & 944/105 & 27 & 2.37 & 81.2 $\to$ 81.7 & 83.5 $\to$ 83.7 & -2.0 \\
cam 4 & 1552/173 & 22 & 2.64 & 63.0 $\to$ 66.0 & 72.0 $\to$ 72.3 & -6.3 \\
cam 5 & 1080/120 & 21 & 2.67 & 61.2 $\to$ 63.3 & 69.6 $\to$ 69.4 & -6.2 \\
cam 6 & 945/105 & 21 & 2.64 & 68.5 $\to$ 69.6 & 74.3 $\to$ 74.8 & -5.1 \\
cam 7 & 891/99 & 19 & 2.67 & 52.4 $\to$ 56.7 & 70.0 $\to$ 69.2 & -12.5 \\
\bottomrule
\end{tabular}}
\end{table}

\section{Limitations}

Most models are a single training run; only the static nano recipe was given a second seed (61.2 and 61.4),
so differences of a few tenths of a point (cross-camera transfer, weather drift, the effect of distillation
on static gates) are within what another seed could move. The VOC baseline of Table~\ref{tab:main} was
stopped early, and the fine-tuning budgets (10 or 20 epochs on VOC, 3 or 20 per camera on ROAD-SEC, four rounds of
five epochs for iterative magnitude pruning) are short by the standards of iterative pruning pipelines.
The runs of Section~\ref{sec:v2} use a different schedule (batch 32, 15 second-phase epochs, RTX 5090) from
Table~\ref{tab:main}, anchored by a control that reruns the original recipe under it. The family comparison
uses YOLOv6 N, S and M trained under our 20-epoch VOC schedule; we did not train intermediate widths, so the
``line'' between members is a linear interpolation between models that exist only at its endpoints. The static
recipe was run on YOLOv6-S at three budgets and on YOLOv6-M at one, silenced alignment only at $\rho = 0.8$, and the
dynamic gater only on the nano model. On ROAD-SEC each static run (global and per camera, at $\rho = 0.8$, $0.7$ and $0.6$) is a single seed, the
gater's masks are compared without recovery, and the no-pruning control was run at one budget. The ROAD-SEC
split is temporal within a camera and every camera is seen in training, so the per-camera models specialize a
detector that already knows the scene rather than adapting to a new one. All accuracy numbers are on VOC and
ROAD-SEC; models were trained at $512{\times}512$ and the other input sizes are evaluated without retraining,
which favours the training resolution; we did not evaluate on COCO or with newer detector families. Latency was
measured on one unit of each device; on the 5090 some measurements shared the GPU with another process, as marked.
The Jetson TX2's Pascal GPU (sm\_62) has no fast INT8 path in TensorRT, so FP16 is the deployed precision there and
INT8 measures a fallback. The Orin Nano has no DLA, so DLA deployment is untested; the Orin results are for one
TensorRT version (10.3), whose kernel choices for INT8 and for the QDQ graphs may change in later releases, and the
aligned-to-32 nano model was given one recovery run. On-device accuracy on the Orin is over 500 test images, on which
neighbouring input sizes differ by less than the subset's noise (the unpruned N scores 64.1 at 384 and 63.4 at 416 pixels).
The entropy calibrator set the input tensor's range of both 416-pixel graphs to 0.45 instead of about 1.0, clipping
every brighter pixel (48.7 mAP in INT8); we set it to the range the calibrator found at every other size and report
that engine. FP8 is post-training only and our FP8 export produced engines that do not work.

\section{Conclusion}

We evaluate YOLOv6-N, YOLOv6-S, and YOLOv6-M. One learned logit per channel, initialized from Taylor importance and trained under a gradual budget on the
network that is deployed, prunes them well and exactly: the nano model keeps 62.1 mAP at 12\% fewer MACs against
63.5, where magnitude pruning to the same MACs keeps 42 and masks from an input-dependent gater 57; the recipe
carries over to YOLOv6-S and M, and once the channels that alignment reopens start silent and activations are
calibrated by percentile, their quantization-aware INT8 engines lose 0.8 and 0.9 points against floating point
(Table~\ref{tab:s}); the aligned YOLOv6-N on the RTX 5090 loses 1.4, from 62.0 in FP16 to 60.6 (Table~\ref{tab:v2trt}). What the removed
channels buy depends on the device. On consumer GPUs a nano detector is launch-bound at batch 1 and pruning pays
in MACs, parameters and engine size, and in latency only at large batches or for the larger models. On a Jetson
Orin Nano the pruned engines gain 1.5--7\% in FP16, because the tensor cores process channels in tiles and a nano
detector at batch 1 does not fill the GPU, and in INT8 a pruned model is only reliably as fast as the unpruned one when its widths are aligned to the
INT8 kernels' 32-channel vectors, not to 8 (aligned to 8, N and S at $\rho = 0.8$ are 5--7\% slower); INT8 and batching are worth 1.3--2.5$\times$ the throughput there, so on a modern edge GPU the order is precision and batch size
first, input size next, and channel pruning last, with widths aligned to 32. On the
older, compute-bound Jetson TX2 the pruned engines are faster and use less energy per image, by half to 0.7 of the
MAC reduction once channel counts are aligned, and at every input size from 352 to 512 pixels pruning removes another
6--8\% of YOLOv6-N's latency for 1.1--1.4 mAP, though at 416 an unpruned N at 384 is faster and more accurate than
the pruned one. At the nano size alone the gain over the unpruned model is modest (1.5\% latency and 5\% energy on the
Orin, 6\% and 7\% on the TX2, for 1.4 mAP); the gain over the alternative pruning methods is large. YOLOv6 is released only at a few fixed widths, and pruning provides operating points between the three we evaluate without
pretraining a new width; those points sit below the line interpolated between the sizes, a pruned M is dominated
by a plain S, and at a matched latency a smaller input alone costs less accuracy than pruning alone. Dynamic gating,
where the work started, did not pay: the gater costs more than the detector it gates, and its masks lose far more
accuracy than static gates. On the fixed cameras of ROAD-SEC the premise of the work holds only in a weak form: one
static mask removes a tenth of the MACs for 0.3 mAP and a quarter for 1.2, far ahead of the gater's masks at the same
cost, per-camera static masks remove no more, and the 2--5 points that per-camera models gain on their own camera
come from training on that camera, not from the mask.

\paragraph{Future work.} Three experiments would settle what this paper can only bound. First, train a real
in-between width (for example YOLOv6 at width 0.375, between N and S) under the same COCO-pretraining and VOC
budget, to replace the interpolated line with a measured model. Second, make the budget aware of the hardware: on the Orin the cost of a layer follows the
tensor-core tiles its channel count fills, so a budget counted in tiles rather than MACs, with widths aligned to
32 from the start, may turn the same accuracy into more time than our MAC budget does; the DLA of the larger Orin
modules is untested. Third, push the ROAD-SEC budget below $\rho = 0.6$: down to a quarter of the
MACs the static masks cost about a point and the camera-specific masks remove no more than the global one, so whether
the scenes allow far more closure, and whether camera masks start to differ there, is open.
We hope the measurements and the failure modes documented here save others the same detours.

\paragraph{Code.} \url{https://github.com/hectorandac/Gated-YOLO} (branch \texttt{v2-exp}); the Jetson scripts and aggregated results are included as ancillary files with this preprint.

\FloatBarrier
\bibliographystyle{plainnat}
\bibliography{refs}

\appendix
\section{Full Jetson Orin Nano measurements}
\label{app:orin}

Tables~\ref{tab:orinfull} and~\ref{tab:orinfull2} list the full measurement matrix behind Section~\ref{sec:orin},
Table~\ref{tab:orinstack} and Figure~\ref{fig:orinpareto}.

\begin{sidewaystable}
\centering
\scriptsize
\caption{Full Jetson Orin Nano Super matrix (continued in Table~\ref{tab:orinfull2}). Size: input size / batch. Engines: \texttt{trtexec -{}-memPoolSize=workspace:1024M} (plus \texttt{-{}-fp16};
\texttt{-{}-int8 -{}-fp16 -{}-calib} for post-training INT8; \texttt{-{}-int8 -{}-fp16} for the QDQ graphs), one shared timing cache;
three runs of 15 s after 3 s of warm-up with \texttt{-{}-useSpinWait}; p50: mean of the run medians $\pm$ their standard
deviation; GPU: median compute time; In: board input (VDD\_IN); mJ: board input per image; Engine: serialized size (MB);
Build: engine build time (s); $T$: maximum GPU temperature (\textdegree C); mAP: on-device over the first 500 VOC2007 test images.}
\label{tab:orinfull}
\setlength{\tabcolsep}{4pt}
\begin{tabular}{lrrrrrrrrrrrr}
\toprule
Model & Prec. & Size/b & p50 (ms) & p99 & GPU & Img/s & In (W) & mJ & Engine & Build & $T$ & mAP \\
\midrule
YOLOv6-N & FP16 & 352/1 & 1.49$\pm$0.00 & 1.50 & 1.41 & 710 & 13.71 & 19.3 & 10.1 & 176 & 43.8 & 61.1 \\
YOLOv6-N & INT8 & 352/1 & 1.20$\pm$0.00 & 1.21 & 1.12 & 893 & 12.04 & 13.5 & 5.4 & 135 & 42.0 & 59.3 \\
YOLOv6-N & FP16 & 384/1 & 1.75$\pm$0.00 & 1.76 & 1.64 & 610 & 13.72 & 22.5 & 10.0 & 189 & 43.6 & 64.1 \\
YOLOv6-N & INT8 & 384/1 & 1.31$\pm$0.00 & 1.32 & 1.21 & 827 & 12.53 & 15.2 & 5.5 & 133 & 42.4 & 62.1 \\
YOLOv6-N & FP16 & 416/1 & 1.82$\pm$0.00 & 1.83 & 1.69 & 590 & 14.38 & 24.3 & 10.1 & 188 & 44.3 & 63.4 \\
YOLOv6-N & INT8 & 416/1 & 1.40$\pm$0.00 & 1.42 & 1.28 & 778 & 12.61 & 16.2 & 5.5 & 14 & 46.7 & 61.6 \\
YOLOv6-N & FP16 & 512/1 & 2.14$\pm$0.00 & 2.16 & 1.93 & 518 & 15.97 & 30.9 & 10.0 & 185 & 45.9 & 65.5 \\
YOLOv6-N & FP32 & 512/1 & 3.61$\pm$0.00 & 3.64 & 3.38 & 296 & 17.62 & 59.6 & 18.8 & 31 & 47.9 & 65.6 \\
YOLOv6-N & INT8 & 512/1 & 1.60$\pm$0.01 & 1.62 & 1.41 & 709 & 13.59 & 19.2 & 5.6 & 134 & 43.8 & 62.7 \\
YOLOv6-N & FP16 & 512/4 & 6.31$\pm$0.00 & 6.38 & 5.36 & 746 & 19.94 & 26.7 & 10.3 & 264 & 49.7 & -- \\
YOLOv6-N & INT8 & 512/4 & 4.28$\pm$0.00 & 4.33 & 3.45 & 1160 & 17.39 & 15.0 & 5.7 & 144 & 47.4 & -- \\
YOLOv6-N & FP16 & 512/8 & 11.80$\pm$0.00 & 12.28 & 9.90 & 799 & 21.11 & 26.4 & 10.3 & 362 & 50.3 & -- \\
YOLOv6-N & INT8 & 512/8 & 7.81$\pm$0.01 & 8.03 & 6.17 & 1295 & 18.83 & 14.5 & 5.7 & 172 & 49.4 & -- \\
N static $\rho=0.8$, aligned to 8 & FP16 & 352/1 & 1.47$\pm$0.01 & 1.47 & 1.38 & 724 & 13.37 & 18.5 & 7.7 & 114 & 43.3 & 60.7 \\
N static $\rho=0.8$, aligned to 8 & INT8 & 352/1 & 1.27$\pm$0.00 & 1.28 & 1.19 & 840 & 11.83 & 14.1 & 4.8 & 67 & 41.7 & 60.0 \\
N static $\rho=0.8$, aligned to 8 & FP16 & 384/1 & 1.72$\pm$0.00 & 1.73 & 1.61 & 619 & 13.33 & 21.5 & 7.7 & 118 & 43.4 & 62.7 \\
N static $\rho=0.8$, aligned to 8 & INT8 & 384/1 & 1.40$\pm$0.00 & 1.41 & 1.30 & 769 & 12.05 & 15.7 & 4.9 & 66 & 41.8 & 59.6 \\
N static $\rho=0.8$, aligned to 8 & FP16 & 416/1 & 1.79$\pm$0.00 & 1.80 & 1.66 & 600 & 13.93 & 23.2 & 7.8 & 121 & 43.9 & 63.2 \\
N static $\rho=0.8$, aligned to 8 & INT8 & 416/1 & 1.50$\pm$0.00 & 1.51 & 1.38 & 723 & 12.32 & 17.0 & 4.9 & 14 & 44.0 & 61.8 \\
N static $\rho=0.8$, aligned to 8 & FP16 & 512/1 & 2.11$\pm$0.00 & 2.12 & 1.90 & 526 & 15.49 & 29.4 & 7.8 & 120 & 45.4 & 64.7 \\
N static $\rho=0.8$, aligned to 8 & INT8 & 512/1 & 1.71$\pm$0.00 & 1.72 & 1.52 & 659 & 13.34 & 20.2 & 5.0 & 68 & 43.3 & 62.6 \\
N static $\rho=0.8$, aligned to 8 & FP16 & 512/4 & 6.18$\pm$0.01 & 6.25 & 5.23 & 765 & 19.53 & 25.5 & 8.0 & 125 & 49.3 & -- \\
N static $\rho=0.8$, aligned to 8 & INT8 & 512/4 & 4.42$\pm$0.01 & 4.46 & 3.58 & 1117 & 17.14 & 15.4 & 5.1 & 68 & 47.5 & -- \\
N static $\rho=0.8$, aligned to 8 & FP16 & 512/8 & 11.61$\pm$0.23 & 12.01 & 9.71 & 823 & 20.83 & 25.3 & 8.1 & 137 & 50.4 & -- \\
N static $\rho=0.8$, aligned to 8 & INT8 & 512/8 & 8.79$\pm$0.71 & 11.05 & 7.15 & 1103 & 17.96 & 16.4 & 5.2 & 116 & 49.0 & -- \\
N static $\rho=0.8$, aligned to 32 & FP16 & 512/1 & 2.11$\pm$0.01 & 2.13 & 1.90 & 527 & 15.83 & 30.1 & 8.6 & 62 & 47.0 & 64.3 \\
N static $\rho=0.8$, aligned to 32 & INT8 & 512/1 & 1.59$\pm$0.00 & 1.60 & 1.40 & 715 & 13.56 & 19.0 & 4.9 & 45 & 45.1 & 61.5 \\
N static $\rho=0.8$, aligned to 32 & FP16 & 512/4 & 6.19$\pm$0.00 & 6.28 & 5.24 & 762 & 19.82 & 26.0 & 8.6 & 71 & 50.5 & -- \\
N static $\rho=0.8$, aligned to 32 & INT8 & 512/4 & 4.21$\pm$0.01 & 4.26 & 3.38 & 1183 & 17.45 & 14.8 & 5.0 & 54 & 48.4 & -- \\
N static $\rho=0.8$, aligned to 32 & FP16 & 512/8 & 11.56$\pm$0.05 & 12.17 & 9.65 & 817 & 21.06 & 25.8 & 8.8 & 89 & 51.5 & -- \\
N static $\rho=0.8$, aligned to 32 & INT8 & 512/8 & 7.69$\pm$0.01 & 8.01 & 6.04 & 1322 & 18.83 & 14.2 & 5.0 & 61 & 49.8 & -- \\
\bottomrule
\end{tabular}
\end{sidewaystable}

\begin{sidewaystable}
\centering
\scriptsize
\caption{Full Jetson Orin Nano Super matrix, continued from Table~\ref{tab:orinfull}; columns as there.}
\label{tab:orinfull2}
\setlength{\tabcolsep}{4pt}
\begin{tabular}{lrrrrrrrrrrrr}
\toprule
Model & Prec. & Size/b & p50 (ms) & p99 & GPU & Img/s & In (W) & mJ & Engine & Build & $T$ & mAP \\
\midrule
YOLOv6-S & FP16 & 512/1 & 3.95$\pm$0.00 & 3.97 & 3.71 & 269 & 19.18 & 71.2 & 36.8 & 131 & 49.2 & 70.9 \\
YOLOv6-S & FP32 & 512/1 & 7.13$\pm$0.01 & 7.53 & 6.88 & 142 & 20.87 & 146.5 & 71.9 & 25 & 51.2 & 71.0 \\
YOLOv6-S & INT8 & 512/1 & 2.40$\pm$0.00 & 2.41 & 2.21 & 453 & 15.62 & 34.5 & 19.0 & 77 & 45.8 & 68.0 \\
YOLOv6-S & FP16 & 512/4 & 13.03$\pm$0.01 & 14.03 & 11.99 & 331 & 22.14 & 66.9 & 36.8 & 167 & 52.4 & -- \\
YOLOv6-S & INT8 & 512/4 & 7.20$\pm$0.00 & 7.63 & 6.31 & 619 & 18.28 & 29.5 & 18.9 & 111 & 48.7 & -- \\
YOLOv6-S & FP16 & 512/8 & 25.71$\pm$0.14 & 28.16 & 23.65 & 336 & 22.47 & 66.8 & 36.6 & 265 & 52.7 & -- \\
YOLOv6-S & INT8 & 512/8 & 15.42$\pm$1.24 & 16.76 & 13.69 & 574 & 18.38 & 32.1 & 19.0 & 177 & 49.9 & -- \\
S static $\rho=0.8$, silenced & FP16 & 512/1 & 3.86$\pm$0.00 & 3.89 & 3.63 & 275 & 18.67 & 67.8 & 27.7 & 128 & 48.7 & 69.5 \\
S static $\rho=0.8$, silenced & INT8 & 512/1 & 2.53$\pm$0.00 & 2.55 & 2.34 & 428 & 14.99 & 35.0 & 15.1 & 70 & 45.1 & 66.1 \\
S static $\rho=0.8$, silenced & FP16 & 512/4 & 12.71$\pm$0.02 & 13.80 & 11.67 & 341 & 21.90 & 64.3 & 27.8 & 164 & 52.1 & -- \\
S static $\rho=0.8$, silenced & INT8 & 512/4 & 7.39$\pm$0.01 & 7.81 & 6.50 & 601 & 17.98 & 29.9 & 15.1 & 96 & 48.3 & -- \\
S static $\rho=0.8$, silenced & FP16 & 512/8 & 25.10$\pm$0.24 & 27.09 & 23.04 & 346 & 22.20 & 64.2 & 27.9 & 222 & 52.1 & -- \\
S static $\rho=0.8$, silenced & INT8 & 512/8 & 16.57$\pm$0.04 & 17.48 & 14.86 & 538 & 17.71 & 32.9 & 15.2 & 118 & 49.6 & -- \\
S static $\rho=0.7$ & FP16 & 512/1 & 3.69$\pm$0.02 & 3.72 & 3.45 & 290 & 18.33 & 63.3 & 22.6 & 135 & 48.3 & 67.9 \\
S static $\rho=0.7$ & INT8 & 512/1 & 2.37$\pm$0.00 & 2.38 & 2.17 & 460 & 15.02 & 32.7 & 12.6 & 79 & 45.2 & 64.3 \\
S static $\rho=0.7$ & FP16 & 512/4 & 12.07$\pm$0.04 & 13.16 & 11.04 & 359 & 21.73 & 60.5 & 22.6 & 150 & 51.8 & -- \\
S static $\rho=0.7$ & INT8 & 512/4 & 6.97$\pm$0.01 & 7.41 & 6.08 & 645 & 17.91 & 27.8 & 12.6 & 112 & 48.1 & -- \\
S static $\rho=0.7$ & FP16 & 512/8 & 23.80$\pm$0.06 & 25.62 & 21.74 & 366 & 22.05 & 60.3 & 22.8 & 221 & 52.1 & -- \\
S static $\rho=0.7$ & INT8 & 512/8 & 13.37$\pm$0.01 & 13.44 & 11.64 & 687 & 18.93 & 27.6 & 12.5 & 123 & 50.8 & -- \\
YOLOv6-M & FP16 & 512/1 & 7.55$\pm$0.01 & 7.58 & 7.31 & 137 & 20.00 & 146.3 & 71.4 & 840 & 49.4 & 74.7 \\
YOLOv6-M & FP32 & 512/1 & 14.49$\pm$0.02 & 14.93 & 14.27 & 70 & 21.26 & 301.8 & 134.8 & 351 & 50.6 & 74.8 \\
YOLOv6-M & INT8 & 512/1 & 4.68$\pm$0.01 & 4.71 & 4.48 & 223 & 16.64 & 74.6 & 38.3 & 1454 & 45.7 & 72.8 \\
M static $\rho=0.8$, silenced & FP16 & 512/1 & 7.26$\pm$0.01 & 7.29 & 7.02 & 142 & 19.65 & 137.9 & 55.7 & 618 & 49.2 & 72.2 \\
M static $\rho=0.8$, silenced & INT8 & 512/1 & 4.57$\pm$0.02 & 4.60 & 4.36 & 229 & 16.34 & 71.3 & 31.2 & 1042 & 45.8 & 71.1 \\
GaterNet alone (ResNet-18) & FP16 & 512/1 & 2.45$\pm$0.01 & 2.51 & 2.27 & 440 & 22.19 & 50.4 & 23.3 & 23 & 52.0 & -- \\
GaterNet alone (ResNet-18) & INT8 & 512/1 & 1.25$\pm$0.00 & 1.26 & 1.12 & 894 & 18.96 & 21.2 & 12.6 & 15 & 49.3 & -- \\
YOLOv6-N QAT & QAT & 512/1 & 1.65$\pm$0.00 & 1.67 & 1.45 & 688 & 13.49 & 19.6 & 5.8 & 253 & 43.0 & 64.6 \\
N static $\rho=0.8$, aligned to 8 QAT & QAT & 512/1 & 1.77$\pm$0.01 & 1.79 & 1.57 & 636 & 13.20 & 20.8 & 5.1 & 40 & 43.2 & 63.0 \\
YOLOv6-S QAT & QAT & 512/1 & 3.26$\pm$0.00 & 3.28 & 3.07 & 326 & 15.90 & 48.8 & 19.5 & 366 & 45.2 & 70.5 \\
S static $\rho=0.8$, silenced QAT & QAT & 512/1 & 3.27$\pm$0.01 & 3.29 & 3.07 & 325 & 15.59 & 47.9 & 15.7 & 51 & 45.4 & 69.0 \\
\bottomrule
\end{tabular}
\end{sidewaystable}

\clearpage
\section{Full Jetson TX2 measurements}
\label{app:tx2}

Table~\ref{tab:tx2} summarizes the TX2 results at batch 1; Tables~\ref{tab:tx2full} and~\ref{tab:tx2full2} give the full matrix and
the batch-size and input-size ablations.

\begin{table*}[!h]
\centering
\small
\caption{YOLOv6 on the Jetson TX2 (MAXN, clocks locked, TensorRT 8.2, batch 1, $512{\times}512$). mAP is
mAP@0.5:0.95 on the full VOC2007 test from the desktop evaluation; $\Delta$ is the change of the on-device FP16
engine against ONNX Runtime FP32 on the same 500 test images. Latency is host-to-host (input copy, inference with
box decoding, output copy), median and 99th percentile over three runs of 15 s each after 3 s of warm-up
(run-to-run standard deviations are below 0.5\%, Tables~\ref{tab:tx2full} and~\ref{tab:tx2full2}). Latency cut is the FP16 latency reduction against the unpruned model of the
same width, $1 - t/t_{\mathrm{unpruned}}$. Power is the mean board input (VDD\_IN) during the timed runs; energy is board input per image.}
\label{tab:tx2}
\resizebox{\linewidth}{!}{%
\begin{tabular}{lrrrrrrrrrr}
\toprule
 & & & & FP32 & \multicolumn{6}{c}{FP16} \\
\cmidrule(lr){5-5} \cmidrule(lr){6-11}
Model & GMACs & mAP & $\Delta$ & p50 (ms) & p50 (ms) & p99 (ms) & Latency cut (\%) & Images/s & Power (W) & mJ/image \\
\midrule
YOLOv6-N & 3.68 & 63.5 & -0.04 & 12.51 & 8.23 & 8.28 & -- & 121 & 13.0 & 107 \\
N static $\rho=0.9$ & 3.44 & 63.3 & +0.07 & 12.14 & 8.28 & 8.33 & -0.7 & 121 & 12.7 & 105 \\
N static $\rho=0.8$ & 3.18 & 61.2 & -0.13 & 11.57 & 8.10 & 8.17 & 1.5 & 123 & 12.7 & 103 \\
N static $\rho=0.8$, aligned, 20 ep & 3.24 & 62.1 & -0.11 & 11.51 & 7.73 & 7.79 & 6.1 & 129 & 12.8 & 99 \\
N static $\rho=0.7$ & 2.93 & 58.4 & +0.03 & 10.83 & 7.46 & 7.54 & 9.3 & 134 & 12.6 & 94 \\
N static $\rho=0.6$ & 2.65 & 53.3 & +0.03 & 10.29 & 7.20 & 7.26 & 12.5 & 139 & 12.6 & 91 \\
N gater mask $\tau=0.5$, best recipe & 3.00 & 57.2 & -0.12 & 11.32 & 7.88 & 7.96 & 4.3 & 127 & 12.7 & 100 \\
N magnitude, 4 rounds & 3.19 & 41.7 & -0.03 & 11.55 & 7.88 & 7.95 & 4.2 & 127 & 13.0 & 103 \\
\midrule
YOLOv6-S & 14.56 & 70.1 & -0.04 & 37.87 & 22.25 & 22.51 & -- & 45 & 15.3 & 340 \\
S static $\rho=0.9$ & 13.89 & 68.9 & -0.06 & 36.71 & 21.69 & 21.95 & 2.5 & 46 & 15.1 & 328 \\
S static $\rho=0.8$, silenced & 13.07 & 67.9 & +0.03 & 35.04 & 20.76 & 20.98 & 6.7 & 48 & 15.0 & 312 \\
S static $\rho=0.7$ & 12.09 & 66.3 & +0.07 & 32.62 & 19.56 & 19.80 & 12.1 & 51 & 14.9 & 291 \\
\midrule
YOLOv6-M & 27.99 & 72.9 & -0.02 & 81.48 & 45.93 & 46.46 & -- & 22 & 15.2 & 699 \\
M static $\rho=0.8$, silenced & 25.45 & 70.4 & -0.08 & -- & 43.02 & 43.45 & 6.3 & 23 & 15.1 & 648 \\
\midrule
GaterNet alone (ResNet-18) & 9.54 & -- & -- & 26.20 & 15.29 & 15.92 & -- & 64 & 15.1 & 237 \\
\bottomrule
\end{tabular}}
\end{table*}

\begin{sidewaystable}
\centering
\scriptsize
\caption{Full Jetson TX2 matrix at batch 1 and $512{\times}512$. Engines: \texttt{trtexec -{}-workspace=1024} (plus \texttt{-{}-fp16},
or \texttt{-{}-int8 -{}-fp16 -{}-calib} with an entropy calibration cache) from opset-13 ONNX with box decoding, input and output in
FP32, one shared timing cache. Each row is three runs of 15 s after 3 s of warm-up with \texttt{-{}-useSpinWait}; p50 is the mean
of the three run medians $\pm$ their standard deviation, p90 and p99 the means of the run percentiles, all host-to-host latency;
GPU is the median GPU compute time. Power rails are tegrastats means over the timed window (VDD\_IN board input, GPU and CPU
rails; the spin-waiting host thread keeps one CPU core busy). mJ is board-input energy per image. Engine: serialized size;
Act.: activation memory of the engine; RAM: increase of system RAM in use over idle (\idleRam{} MB); Build: engine build
time in s; $T$: maximum GPU temperature (\textdegree C); the GPU clock stayed at 1300 MHz in every run. mAP: ONNX Runtime
FP32 on the host and the TX2 engine on the device, on the same 500 VOC2007 test images.}
\label{tab:tx2full}
\setlength{\tabcolsep}{3pt}
\resizebox{\textheight}{!}{%
\begin{tabular}{lrrrrrrrrrrrrrrrrr}
\toprule
Model & Prec. & p50 (ms) & p90 & p99 & GPU & Img/s & In (W) & GPU (W) & CPU (W) & mJ & Engine (MB) & Act. (MB) & RAM (MB) & Build & $T$ & mAP host & mAP TX2 \\
\midrule
YOLOv6-N & FP16 & 8.23$\pm$0.02 & 8.25 & 8.28 & 8.04 & 121.4 & 13.00 & 7.30 & 1.00 & 107 & 23.1 & 5.5 & 654 & 36 & 38.0 & 65.6 & 65.6 \\
YOLOv6-N & FP32 & 12.51$\pm$0.01 & 12.56 & 12.61 & 12.32 & 79.9 & 14.98 & 8.42 & 1.16 & 187 & 45.0 & 9.0 & 648 & 45 & 39.0 & 65.6 & 65.6 \\
YOLOv6-N & INT8 & 8.22$\pm$0.01 & 8.25 & 8.27 & 8.04 & 121.5 & 12.96 & 7.25 & 1.00 & 107 & 23.3 & 5.5 & 653 & 293 & 37.5 & 65.6 & 65.6 \\
N static $\rho=0.9$ & FP16 & 8.28$\pm$0.01 & 8.31 & 8.33 & 8.10 & 120.6 & 12.72 & 7.12 & 1.00 & 105 & 21.4 & 5.4 & 656 & 110 & 37.0 & 65.8 & 65.9 \\
N static $\rho=0.9$ & FP32 & 12.14$\pm$0.00 & 12.20 & 12.26 & 11.95 & 82.3 & 14.82 & 8.33 & 1.16 & 180 & 41.1 & -- & 679 & 69 & 40.0 & 65.8 & -- \\
N static $\rho=0.8$ & FP16 & 8.10$\pm$0.01 & 8.14 & 8.17 & 7.92 & 123.3 & 12.71 & 6.95 & 1.16 & 103 & 17.9 & 5.1 & 642 & 362 & 36.0 & 63.7 & 63.5 \\
N static $\rho=0.8$ & FP32 & 11.57$\pm$0.01 & 11.62 & 11.68 & 11.38 & 86.3 & 14.67 & 8.20 & 1.16 & 170 & 34.0 & -- & 679 & 17 & 40.5 & 63.7 & -- \\
N static $\rho=0.8$, aligned & FP16 & 7.75$\pm$0.01 & 7.79 & 7.83 & 7.56 & 128.9 & 12.91 & 7.04 & 1.20 & 100 & 18.1 & 5.1 & 645 & 190 & 36.0 & 63.1 & 63.1 \\
N static $\rho=0.8$, aligned, 20 ep & FP16 & 7.73$\pm$0.01 & 7.76 & 7.79 & 7.54 & 129.3 & 12.82 & 7.04 & 1.12 & 99 & 18.1 & 5.1 & 637 & 26 & 36.5 & 64.8 & 64.7 \\
N static $\rho=0.8$, aligned, 20 ep & FP32 & 11.51$\pm$0.00 & 11.56 & 11.62 & 11.32 & 86.8 & 14.78 & 8.25 & 1.17 & 170 & 34.5 & 8.2 & 657 & 16 & 39.5 & 64.8 & 64.8 \\
N static $\rho=0.8$, aligned, 20 ep & INT8 & 7.73$\pm$0.01 & 7.75 & 7.78 & 7.55 & 129.3 & 12.64 & 7.04 & 1.01 & 98 & 18.2 & 5.1 & 659 & 164 & 37.0 & 64.8 & 64.7 \\
N static $\rho=0.7$ & FP16 & 7.46$\pm$0.00 & 7.50 & 7.54 & 7.28 & 133.8 & 12.63 & 6.90 & 1.17 & 94 & 14.4 & 5.1 & 643 & 195 & 36.0 & 60.5 & 60.5 \\
N static $\rho=0.7$ & FP32 & 10.83$\pm$0.01 & 10.88 & 10.95 & 10.65 & 92.2 & 14.60 & 8.15 & 1.16 & 158 & 27.1 & -- & 686 & 15 & 40.5 & 60.5 & -- \\
N static $\rho=0.6$ & FP16 & 7.20$\pm$0.01 & 7.22 & 7.26 & 7.01 & 138.8 & 12.58 & 6.83 & 1.18 & 91 & 11.5 & 5.0 & 643 & 192 & 35.5 & 56.1 & 56.2 \\
N static $\rho=0.6$ & FP32 & 10.29$\pm$0.01 & 10.34 & 10.40 & 10.10 & 97.1 & 14.44 & 8.02 & 1.19 & 149 & 21.3 & -- & 694 & 16 & 40.5 & 56.1 & -- \\
N gater mask $\tau=0.5$ (Tab.~\ref{tab:ft}) & FP16 & 8.05$\pm$0.01 & 8.08 & 8.12 & 7.86 & 124.1 & 12.78 & 6.99 & 1.15 & 103 & 17.8 & 5.3 & 638 & 196 & 36.0 & 57.9 & 58.0 \\
\quad aligned & FP16 & 7.87$\pm$0.02 & 7.90 & 7.94 & 7.68 & 126.9 & 12.91 & 7.10 & 1.14 & 102 & 18.1 & 5.2 & 644 & 161 & 36.0 & 59.1 & 59.1 \\
N gater mask $\tau=0.5$, best recipe & FP16 & 7.88$\pm$0.01 & 7.91 & 7.96 & 7.69 & 126.8 & 12.70 & 6.95 & 1.14 & 100 & 17.5 & 5.2 & 658 & 203 & 36.0 & 59.7 & 59.6 \\
N gater mask $\tau=0.5$, best recipe & FP32 & 11.32$\pm$0.01 & 11.37 & 11.44 & 11.13 & 88.2 & 14.66 & 8.22 & 1.15 & 166 & 33.0 & -- & 687 & 16 & 40.5 & 59.7 & -- \\
N magnitude, 4 rounds & FP16 & 7.88$\pm$0.01 & 7.92 & 7.95 & 7.70 & 126.7 & 13.01 & 7.17 & 1.15 & 103 & 21.1 & 4.5 & 636 & 206 & 36.0 & 42.1 & 42.1 \\
N magnitude, 4 rounds & FP32 & 11.55$\pm$0.01 & 11.61 & 11.67 & 11.37 & 86.5 & 14.80 & 8.32 & 1.16 & 171 & 41.0 & -- & 682 & 17 & 40.5 & 42.1 & -- \\
YOLOv6-S & FP16 & 22.25$\pm$0.02 & 22.36 & 22.51 & 22.06 & 44.9 & 15.28 & 8.61 & 1.17 & 340 & 88.6 & 9.0 & 644 & 269 & 39.0 & 71.1 & 71.0 \\
YOLOv6-S & FP32 & 37.87$\pm$0.02 & 38.10 & 38.32 & 37.68 & 26.4 & 16.73 & 9.58 & 1.20 & 634 & 175.9 & 18.0 & 656 & 16 & 41.5 & 71.1 & 71.1 \\
YOLOv6-S & INT8 & 22.17$\pm$0.01 & 22.22 & 22.31 & 21.98 & 45.1 & 15.08 & 8.67 & 1.02 & 334 & 88.8 & 9.0 & 657 & 372 & 40.5 & 71.1 & 71.0 \\
S static $\rho=0.9$ & FP16 & 21.69$\pm$0.02 & 21.80 & 21.95 & 21.50 & 46.1 & 15.12 & 8.53 & 1.17 & 328 & 79.3 & 9.0 & 649 & 219 & 39.0 & 70.6 & 70.6 \\
S static $\rho=0.9$ & FP32 & 36.71$\pm$0.02 & 36.90 & 37.08 & 36.53 & 27.2 & 16.60 & 9.52 & 1.19 & 610 & 156.6 & -- & 687 & 16 & 43.0 & 70.6 & -- \\
S static $\rho=0.8$, silenced & FP16 & 20.76$\pm$0.03 & 20.87 & 20.98 & 20.57 & 48.1 & 15.02 & 8.46 & 1.18 & 312 & 66.6 & 8.7 & 647 & 243 & 38.5 & 69.6 & 69.6 \\
S static $\rho=0.8$, silenced & FP32 & 35.04$\pm$0.02 & 35.22 & 35.40 & 34.85 & 28.5 & 16.58 & 9.46 & 1.19 & 582 & 131.2 & 17.3 & 655 & 16 & 42.0 & 69.6 & 69.6 \\
S static $\rho=0.8$, silenced & INT8 & 20.65$\pm$0.02 & 20.70 & 20.81 & 20.46 & 48.4 & 14.88 & 8.57 & 1.01 & 307 & 66.7 & 8.7 & 659 & 241 & 39.5 & 69.6 & 69.6 \\
S static $\rho=0.7$ & FP16 & 19.56$\pm$0.01 & 19.65 & 19.80 & 19.37 & 51.1 & 14.89 & 8.39 & 1.17 & 291 & 53.8 & 8.2 & 644 & 225 & 38.5 & 67.9 & 68.0 \\
S static $\rho=0.7$ & FP32 & 32.62$\pm$0.02 & 32.81 & 33.00 & 32.43 & 30.6 & 16.50 & 9.43 & 1.19 & 539 & 105.8 & -- & 691 & 17 & 43.0 & 67.9 & -- \\
YOLOv6-M & FP16 & 45.93$\pm$0.05 & 46.14 & 46.46 & 45.74 & 21.7 & 15.21 & 8.64 & 1.18 & 699 & 154.7 & 16.2 & 655 & 1209 & 39.0 & 74.7 & 74.7 \\
YOLOv6-M & FP32 & 81.48$\pm$0.04 & 82.00 & 82.42 & 81.29 & 12.3 & 16.16 & 9.23 & 1.19 & 1318 & 307.0 & 32.4 & 1009 & 35 & 41.0 & 74.7 & 74.7 \\
M static $\rho=0.8$, silenced & FP16 & 43.02$\pm$0.01 & 43.22 & 43.45 & 42.83 & 23.2 & 15.06 & 8.51 & 1.19 & 648 & 120.1 & 16.1 & 659 & 1099 & 38.5 & 72.3 & 72.2 \\
GaterNet alone (ResNet-18) & FP16 & 15.29$\pm$0.04 & 15.62 & 15.92 & 15.13 & 63.6 & 15.05 & 8.62 & 1.01 & 237 & 57.8 & -- & 655 & 68 & 40.0 & -- & -- \\
GaterNet alone (ResNet-18) & FP32 & 26.20$\pm$0.13 & 26.98 & 27.54 & 26.03 & 37.4 & 16.31 & 9.37 & 1.02 & 436 & 114.2 & -- & 657 & 6 & 41.5 & -- & -- \\
\bottomrule
\end{tabular}}
\end{sidewaystable}

\begin{sidewaystable}
\centering
\scriptsize
\caption{Jetson TX2, batch-size and input-size ablations (FP16), measured and reported as in Table~\ref{tab:tx2full}.
Latency is per batch; images/s and energy are per image. mAP: full VOC2007 test, ONNX Runtime FP32 on the host, batch-1 graphs (models trained at $512{\times}512$, evaluated at other sizes without retraining).}
\label{tab:tx2full2}
\setlength{\tabcolsep}{3pt}
\resizebox{\textheight}{!}{%
\begin{tabular}{lrrrrrrrrrrrrrrrrr}
\toprule
Model & Prec. & Size & Batch & p50 (ms) & p90 & p99 & GPU & Img/s & In (W) & GPU (W) & CPU (W) & mJ & Engine (MB) & RAM (MB) & Build & $T$ & mAP \\
\midrule
YOLOv6-N & FP16 & 352 & 1 & 5.46$\pm$0.01 & 5.48 & 5.50 & 5.37 & 183.0 & 11.87 & 6.73 & 0.98 & 65 & 14.5 & 631 & 258 & 35.0 & 59.9 \\
YOLOv6-N & FP16 & 384 & 1 & 5.89$\pm$0.01 & 5.91 & 5.93 & 5.79 & 169.6 & 12.29 & 6.81 & 0.93 & 72 & 22.8 & 616 & 252 & 35.0 & 61.2 \\
YOLOv6-N & FP16 & 416 & 1 & 7.08$\pm$0.00 & 7.12 & 7.16 & 6.96 & 141.0 & 12.81 & 6.94 & 1.15 & 91 & 22.8 & 673 & 264 & 36.5 & 62.0 \\
YOLOv6-N & FP16 & 512 & 4 & 29.75$\pm$0.05 & 29.86 & 30.01 & 29.01 & 134.4 & 14.26 & 7.99 & 1.17 & 106 & 23.2 & 675 & 260 & 38.0 & -- \\
YOLOv6-N & FP16 & 512 & 8 & 58.43$\pm$0.02 & 58.62 & 58.78 & 56.97 & 136.8 & 14.45 & 8.13 & 1.17 & 106 & 23.2 & 672 & 300 & 38.5 & -- \\
YOLOv6-N & FP16 & 640 & 1 & 13.97$\pm$0.01 & 14.02 & 14.09 & 13.68 & 71.5 & 13.61 & 7.66 & 1.19 & 190 & 15.6 & 682 & 304 & 38.0 & 62.9 \\
N static $\rho=0.8$, aligned, 20 ep & FP16 & 352 & 1 & 5.09$\pm$0.01 & 5.10 & 5.12 & 5.00 & 196.2 & 11.60 & 6.52 & 0.98 & 59 & 12.5 & 632 & 162 & 35.0 & 58.8 \\
N static $\rho=0.8$, aligned, 20 ep & FP16 & 384 & 1 & 5.43$\pm$0.00 & 5.45 & 5.47 & 5.32 & 184.1 & 12.14 & 6.67 & 0.99 & 66 & 17.7 & 631 & 160 & 35.0 & 60.1 \\
N static $\rho=0.8$, aligned, 20 ep & FP16 & 416 & 1 & 6.62$\pm$0.01 & 6.66 & 6.70 & 6.50 & 150.7 & 12.58 & 6.77 & 1.17 & 83 & 17.7 & 676 & 168 & 36.5 & 60.8 \\
N static $\rho=0.8$, aligned, 20 ep & FP16 & 512 & 4 & 27.60$\pm$0.02 & 27.69 & 27.79 & 26.86 & 144.9 & 14.11 & 7.87 & 1.20 & 97 & 18.1 & 671 & 142 & 38.0 & -- \\
N static $\rho=0.8$, aligned, 20 ep & FP16 & 512 & 8 & 54.29$\pm$0.01 & 54.48 & 54.73 & 52.82 & 147.3 & 14.31 & 8.00 & 1.20 & 97 & 18.1 & 679 & 160 & 38.5 & -- \\
N static $\rho=0.8$, aligned, 20 ep & FP16 & 640 & 1 & 12.89$\pm$0.02 & 12.94 & 13.01 & 12.60 & 77.5 & 13.54 & 7.44 & 1.18 & 175 & 14.4 & 680 & 188 & 38.0 & 60.8 \\
YOLOv6-S & FP16 & 416 & 1 & 19.82$\pm$0.03 & 19.95 & 20.06 & 19.70 & 50.4 & 14.83 & 8.18 & 1.18 & 294 & 88.3 & 681 & 243 & 39.5 & 69.2 \\
YOLOv6-S & FP16 & 512 & 4 & 86.00$\pm$0.05 & 86.42 & 86.94 & 85.27 & 46.5 & 15.69 & 8.93 & 1.18 & 338 & 88.6 & 675 & 265 & 40.5 & -- \\
YOLOv6-S & FP16 & 512 & 8 & 170.73$\pm$0.15 & 171.66 & 172.46 & 169.27 & 46.8 & 15.79 & 9.00 & 1.18 & 337 & 88.8 & 682 & 359 & 41.0 & -- \\
YOLOv6-S & FP16 & 640 & 1 & 40.82$\pm$0.10 & 41.05 & 41.27 & 40.52 & 24.5 & 15.37 & 8.70 & 1.18 & 628 & 57.1 & 683 & 281 & 40.5 & 69.2 \\
S static $\rho=0.7$ & FP16 & 416 & 1 & 17.07$\pm$0.02 & 17.19 & 17.29 & 16.95 & 58.5 & 14.49 & 8.04 & 1.15 & 248 & 51.6 & 677 & 204 & 39.0 & 65.8 \\
S static $\rho=0.7$ & FP16 & 512 & 4 & 74.69$\pm$0.11 & 75.00 & 75.34 & 73.94 & 53.5 & 15.50 & 8.79 & 1.21 & 290 & 53.9 & 675 & 209 & 40.5 & -- \\
S static $\rho=0.7$ & FP16 & 512 & 8 & 148.38$\pm$0.26 & 149.03 & 149.86 & 146.92 & 53.9 & 15.55 & 8.85 & 1.17 & 289 & 54.0 & 677 & 252 & 40.5 & -- \\
S static $\rho=0.7$ & FP16 & 640 & 1 & 33.93$\pm$0.06 & 34.13 & 34.34 & 33.64 & 29.4 & 15.15 & 8.48 & 1.17 & 514 & 47.0 & 685 & 249 & 40.0 & 63.5 \\
\bottomrule
\end{tabular}}
\end{sidewaystable}

\clearpage

\end{document}